\PassOptionsToPackage{expansion=false}{microtype}
\PassOptionsToPackage{dvipsnames}{xcolor}
\documentclass[11pt]{article}
\usepackage{b3}
\usepackage{xspace}
\usepackage{multirow}
\usepackage{placeins}
\usepackage{float}

\usepackage{cuted} %

\usepackage{currfile} %

\usepackage{caption} %

\usepackage{stfloats} %
\usepackage{placeins} %
\usepackage{algorithm} %
\usepackage{algpseudocode}

\usepackage[T1]{fontenc}
\usepackage{graphicx}
\usepackage{amsmath,amssymb,amsfonts,bm}
\usepackage{booktabs,multirow,array,tabularx}
\usepackage{siunitx}
\usepackage{xspace}
\usepackage[dvipsnames]{xcolor}
\usepackage{colortbl}
\definecolor{pbtint}{HTML}{EDF2F9}
\usepackage{tikz}

\newcommand{\method}{PokeBot\xspace}
\newcommand{\probecost}{US\$20\xspace}

\newcommand{\vect}[1]{\bm{#1}}

\definecolor{cFit}{HTML}{1D5F86}    %
\definecolor{cVLM}{HTML}{C8641E}    %
\definecolor{cStill}{HTML}{8C8C8C}  %
\definecolor{cTrack}{HTML}{2D7A4B}  %
\definecolor{cForce}{HTML}{B23B2A}  %
\definecolor{cStage}{HTML}{E8EBE5}  %

\definecolor{cCardRule}{HTML}{235D82}
\definecolor{cCardFill}{HTML}{EEF4FA}

\newcommand{\keycard}[1]{#1} %

\usetikzlibrary{shadows.blur}
\definecolor{cUR}{HTML}{3D6FB6}
\newsavebox{\pimgbox}
\newcommand{\panelimg}[1]{%
  \sbox{\pimgbox}{\includegraphics[width=\dimexpr\linewidth-5bp\relax]{#1}}%
  \begin{tikzpicture}
    \fill[cUR!8,rounded corners=3pt] (-2.5bp,-2.5bp) rectangle (\dimexpr\wd\pimgbox+2.5bp\relax,\dimexpr\ht\pimgbox+2.5bp\relax);
    \fill[white,rounded corners=2pt,blur shadow={shadow blur steps=14,shadow blur radius=1.6pt,shadow xshift=0pt,shadow yshift=-0.7pt,shadow opacity=28}] (0,0) rectangle (\wd\pimgbox,\ht\pimgbox);
    \begin{scope}
      \clip[rounded corners=2pt] (0,0) rectangle (\wd\pimgbox,\ht\pimgbox);
      \node[anchor=south west,inner sep=0pt] at (0,0) {\usebox{\pimgbox}};
    \end{scope}
    \draw[black!14,line width=0.3pt,rounded corners=2pt] (0,0) rectangle (\wd\pimgbox,\ht\pimgbox);
  \end{tikzpicture}%
}

\makeatletter
\DeclareRobustCommand\onedot{\futurelet\@let@token\@onedot}
\def\@onedot{\ifx\@let@token.\else.\null\fi\xspace}
\makeatother
\def\eg{\emph{e.g}\onedot}
\makeatletter\g@addto@macro\UrlBreaks{\do\-\do\_\do\.\do\=}\makeatother
\newcommand{\fitcol}[1]{\resizebox{\ifdim\width>\columnwidth\columnwidth\else\width\fi}{!}{#1}}
\usepackage[capitalize,noabbrev]{cleveref}
\definecolor{cvprblue}{rgb}{0.21,0.49,0.74}

\makeatletter\@ifundefined{iflatexml}{\IfFileExists{latexml.sty}{\usepackage{latexml}}{\newif\iflatexml}}{}\makeatother
\title{{\fontsize{34}{38}\selectfont PokeBot}\iflatexml\else\hspace{0.3em}\raisebox{-0.12in}{\includegraphics[height=0.62in]{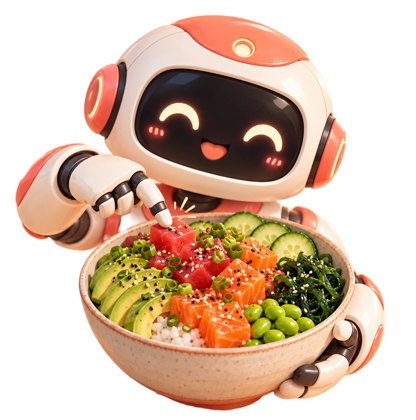}}\fi}
\renewcommand{\jhusubtitlefont}{\sffamily\Large\color{JHUInk}}
\jhusubtitle{Physics-Ready Digital Twins from a Phone and a Poke}
\author{\normalsize\color{JHUSlate} Yuze Cai \quad Zehao Wen \quad Justin Ely \quad Tuhin Basu \quad Yash Jangir \quad Homanga Bharadhwaj}
\jhuinstitution{}
\jhucontact{}
\jhulogos{\includegraphics[height=0.40in,trim=92.9 90.9 92.7 90.7,clip]{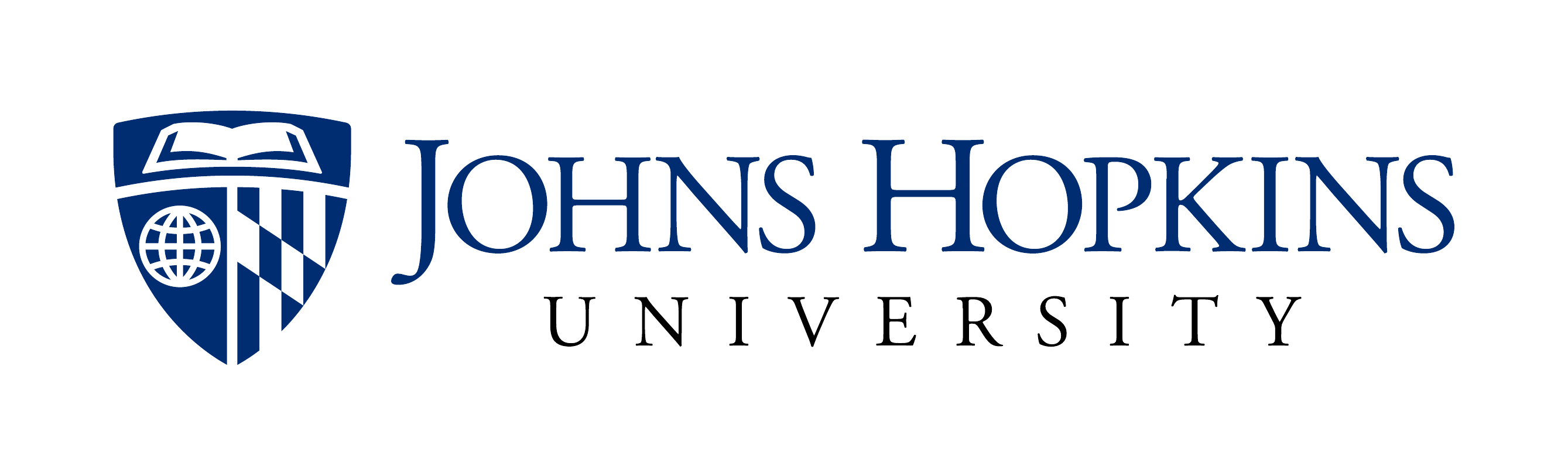}}
\jhuvenue{}
\jhurunningtitle{PokeBot}
\date{}
\hypersetup{pdftitle={PokeBot: Physics-Ready Digital Twins from a Phone and a Poke},
  pdfauthor={Yuze Cai, Zehao Wen, Justin Ely, Tuhin Basu, Yash Jangir, Homanga Bharadhwaj}}
\begin{document}
\newgeometry{margin=1in,top=0.70in,headheight=18pt,headsep=16pt,footskip=32pt}
\tcbset{jhu title panel/.append style={top=3pt,bottom=3pt}}
\enlargethispage{\baselineskip}
 \maketitle
\vspace{-\baselineskip}
\begingroup
\setlength{\intextsep}{5pt}
\begin{figure}[H]
\centering
\includegraphics[width=\textwidth]{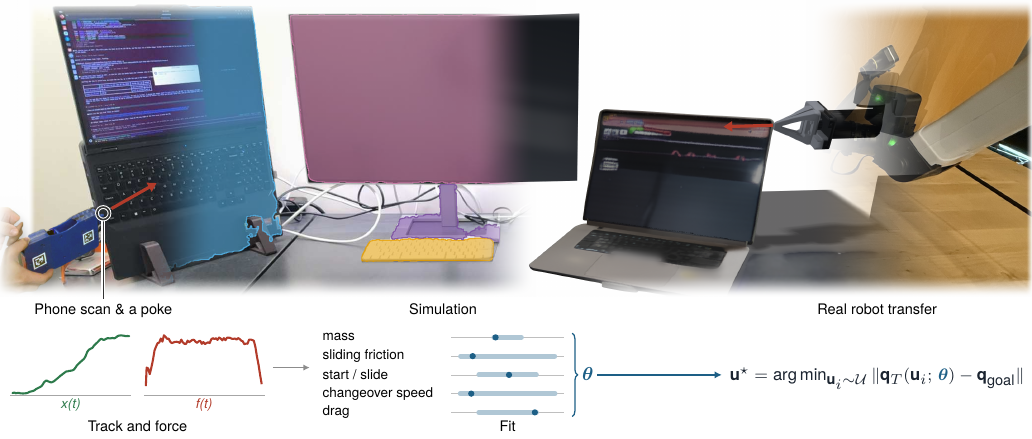}
\caption{\textbf{\method overview.} \method turns a few monocular clips of a human poking objects, with the force of each poke measured by a handheld probe, into simulation assets with accurate interaction physics. Furthermore, we demonstrate that robots can plan real manipulation tasks on these assets across 129 robot runs. }
\label{fig:teaser}
\end{figure}

\endgroup
\vspace{34pt}
\begin{abstract}
Visual reconstruction tools for real2sim recover object shapes \citep{sam3dteam2025sam3d,shen2023anything3d}, but appearance alone does not uniquely determine interaction physics properties like friction or mass distribution. We introduce PokeBot, a cheap and accessible framework which turns human-driven pokes with force reading and single-phone captures into simulator assets rich in interaction physics that are useful for real2sim2real manipulation. PokeBot provides the missing interaction measurements: a person pushing objects with a US\$20 force probe and a phone/tablet with LiDAR depth. Our key insight is that foundation vision models can now recover object geometry and motion from a phone's color video and depth~\citep{sam3dteam2025sam3d,foundationposepp2025}, while humans can choose informative pushes from our strong object interaction intuitions. Together, these enable system identification with a single force sensor, without motion capture, multi-axis force/torque sensors or robots~\citep{engelbracht2026forcetwin,yu2016million,pfaff2025scalablereal2sim}. PokeBot scales to complex environments and objects. Paired with recent advances in monocular agentic scene-reconstruction methods~\citep{ma2026rest3d}, PokeBot identifies and produces entire structured scenes with sliding and articulated objects, such as a kitchen counter or an office desk. Across 404 held-out pokes on 35 objects and articulated parts, 21 of them in 3 scanned scenes, the fitted twins reduce the interaction motion prediction error on unseen pokes by 58--72\% compared with assets whose physics come from VLM guesses. We also demonstrate sim2real transfer of PokeBot assets in 129 real robot rollouts across three different embodiments.

\par\smallskip\noindent
{\sffamily\bfseries\color{JHUHeritageBlue}Project Page:} \href{https://poke-it-bot.github.io/}{poke-it-bot.github.io}
\end{abstract}
\restoregeometry
\setlength{\columnsep}{0.25in}
\twocolumn
\section{Introduction}
\begin{figure}[b]
\centering
\includegraphics[width=\columnwidth]{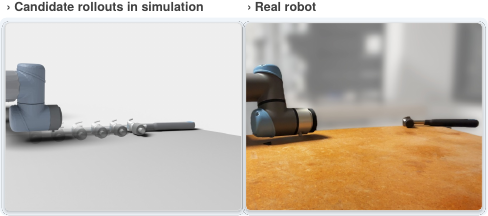}
\caption{\textbf{Planning in simulation} with a digital twin is particularly critical for heavy, sharp or fragile objects, such as this hammer.}
\label{fig:plan}
\end{figure}

\textbf{How can we teach our new home robot to gently swing our bedroom door closed instead of slamming it?}
As robots enter private homes and venture into environments outside their training data distribution,
simulators that accurately predict the outcome of each interaction become essential
for robots to plan effectively and act safely. One prominent option for planning before acting is real2sim~\citep{shen2026fourdcodebench,chen2026agenticreal2sim,ma2026rest3d}, which builds a digital twin of the robot's own environment so that it can plan or learn in the twin before it acts in the real scene (\cref{fig:plan}). The quality of the plan depends on how well the twin predicts the response of objects to interaction.

Over the past years, there has been tremendous progress in scaling real2sim from vision: object mesh generation~\citep{sam3dteam2025sam3d,shen2023anything3d}, tool articulation~\citep{mazur2026agentstar,zhang2026trackarticulateact}, and agentic pipelines that combine vision tools for composing entire simulated scenes~\citep{ma2026rest3d,fu2024anyhome}. As a result, a phone/tablet capture is now enough to build a simulated scene that matches the
real scene in appearance and geometry.
\keycard{However, these scenes derived from vision inherit no physical properties: friction, mass distribution and
joint damping cannot be recovered from appearance alone.}
An opaque box, a closed clothing drawer, or an antique knife bought from a thrift shop reveals little physical information from their appearance, but such information is critical for their safe handling. Currently, most work that closes this physics gap in real2sim either trains a separate
exploration policy for the robot~\citep{adami2026real2simbt,aoyama2025pokestrike,memmel2024asid}, which is costly
to set up, risks the same out-of-distribution failures, or relies on specialized lab equipment for
system identification, such as instrumented force/torque tools, motion capture or robot
arms~\citep{engelbracht2026forcetwin,yu2016million,pfaff2025scalablereal2sim}. Yet a robot does not need lab-grade measurement of every physical parameter, only of those that govern task-specific behaviors.

\begin{figure}[t]
  \centering
  \panelimg{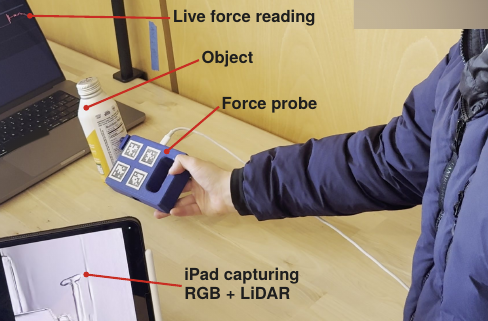}
  \caption{\textbf{PokeBot setup.} A person pokes an object with the PokeBot force probe while a phone/tablet records the interaction in RGB and LiDAR depth.}
  \label{fig:setup}
\end{figure}

To close this physics gap, we introduce \textbf{\method, which reconciles the two using only a phone/tablet and a US\$20 force probe.}
\keycard{Inspired by how humans learn the physics of objects through play~\citep{gibson1988exploratory,agrawal2016poke},
we ask whether a few minutes of a person poking around a kitchen or an office, with the force
of each poke and the motion it causes, is enough to rebuild the entire scene as a simulation that responds to physical interactions like the real one.}
\method answers this question in four steps.
\begin{itemize}
  \item[] \textbf{First,} a person pokes each object with a handheld force probe while a phone/tablet records
RGB video and LiDAR depth (\cref{fig:setup}).
  \item[] \textbf{Second,} off-the-shelf vision models~\citep{carion2026sam3,sam3dteam2025sam3d,foundationposepp2025} reconstruct and track every object and articulated part.
  \item[] \textbf{Third,} the recorded forces are replayed at the measured contact points in a JAX~\citep{bradbury2018jax} rigid-body simulator, and a CEM
search fits each object's mass distribution and friction map, or each joint's friction and
damping, until the simulated motion matches the tracked motion.
  \item[] \textbf{Fourth,} robots plan on the resulting assets in simulator~\citep{todorov2012mujoco} and execute on the real objects.
\end{itemize}
\textbf{Our contributions are}:
\begin{itemize}
  \item a low-cost capture setup that records synchronized force, contact and motion from human pokes with one phone;
  \item a pipeline that combines agentic scene reconstruction with physics identification, turning one scan and a few
        pokes into a simulation-ready scene of sliding objects and articulated parts;
  \item an evaluation on held-out pokes against physics guessed by state-of-the-art VLMs; and
  \item 129 real robot rollouts demonstrating sim2real transfer of PokeBot assets, across three different embodiments. 
\end{itemize}
\section{Related work}
\label{sec:related}

\paragraph{Physics from video.}
For deformable objects, recent works like MonoPhysics~\citep{rho2026monophysics} and EgoPhys~\citep{kim2026egophys} show that a monocular or egocentric video of deformable object interaction can be sufficient for fitting material properties such as stiffness and plasticity in a simulator~\citep{jatavallabhula2021gradsim}. We take inspiration from this finding and ask the same question for rigid and articulated objects, whose physics appears not in deformation but in displacement and thus requires a different formulation.

\paragraph{Interactive identification.}
Prior works identify physical parameters of rigid and articulated objects with robots, using wrist force/torque sensors or joint torques~\citep{zhu2025oneshot,he2026rigpi,pfaff2025scalablereal2sim}, and fit them by matching the robot's pushes in a differentiable physics simulation~\citep{song2020identifying,song2020slide,lecleach2023dano}.
This requires a robot in the scene before the physics of the scene is known.
Other works let a person apply the force through an instrumented tool.
ForceTwin identifies doors and drawers with a handheld 6-axis force/torque gripper~\citep{engelbracht2026forcetwin} tracked by Project Aria glasses~\citep{engel2023projectaria}, and Baum et al.\ use an instrumented handle with motion capture~\citep{baum2026admittance}.
\method keeps the person and the measured force, but replaces the lab-grade sensors with a US\$20 one-axis probe and a phone, and applies them to both sliding objects and articulated parts across whole scenes.

\paragraph{Real2sim from vision.}
A growing line of work estimates physical properties directly from appearance. PhysGS~\citep{chopra2025physgs} and PhysVGGT~\citep{paul2026physvggt} predict friction, hardness, and mass from images with vision-language priors, and PhysQuantAgent~\citep{yokomizo2026physquantagent} prompts a VLM for the mass of household objects. Frontier VLMs have also improved substantially on robotics benchmarks~\citep{anthropic2026fable}, and can guess plausible friction and mass from surface material and common-sense knowledge. However, object appearance and motion alone do not uniquely decouple values such as mass and friction: two objects with different masses and coefficients of friction can look identical under movement (\cref{fig:heavier}). \method decouples these values by supplying the force behind these motions (\cref{fig:heavier_probe}).

\par\smallskip\noindent
\begin{minipage}{\linewidth}
\centering
\panelimg{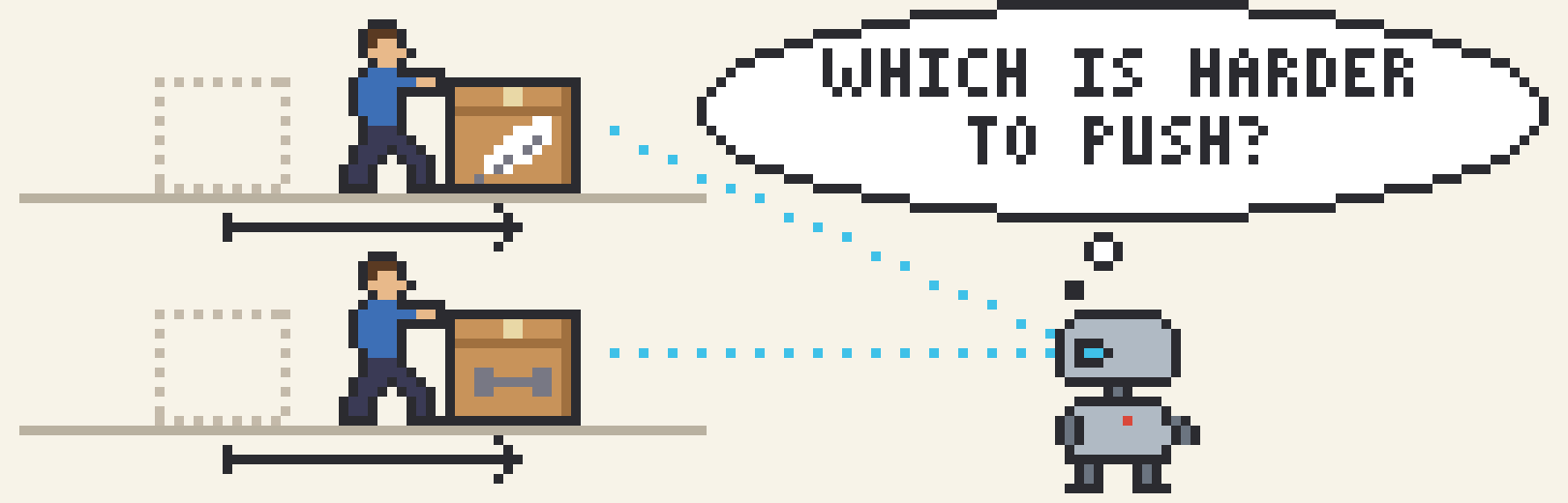}
\captionof{figure}{\textbf{Which box is harder to push?} Video alone cannot tell.}
\label{fig:heavier}
\end{minipage}
\par

\par\smallskip\noindent
\begin{minipage}{\linewidth}
\centering
\panelimg{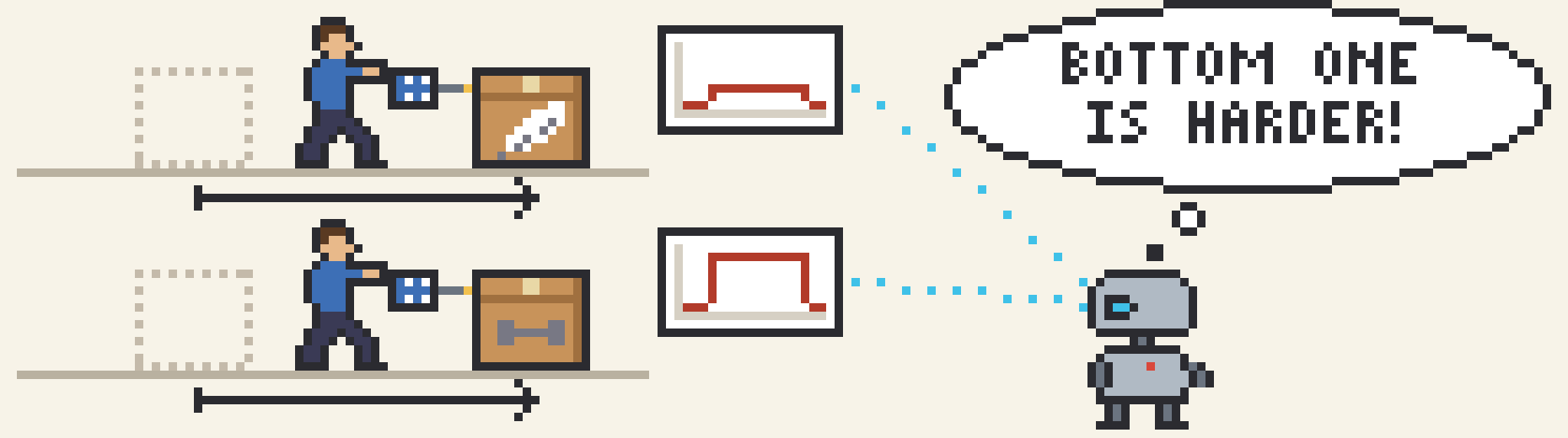}
\captionof{figure}{\textbf{A poke with force reading settles it.}}
\label{fig:heavier_probe}
\end{minipage}
\par\smallskip

\section{Method}
\label{sec:method}

\subsection{Setup}
A PokeBot session needs minimal equipment (\cref{fig:setup}): a handheld force probe, a fixed phone or tablet that records RGB and LiDAR depth, a laptop that receives the force readings, and the object. The person pokes the object up to 20 times with the force-reading tip of the probe. The load cell reads a force for a median of \SI{1.0}{s} per poke, and the pokes vary in speed and location based on human intuition about the downstream task. For example, a heavy box receives slow and steady pokes to match how a robot would nudge it across a table, whereas a box we expect to strike receives quick taps that let it coast after release (\cref{fig:pokes}). 

\par\vspace{6pt}\noindent\begin{minipage}{\linewidth}
  \centering
  \includegraphics[width=\linewidth]{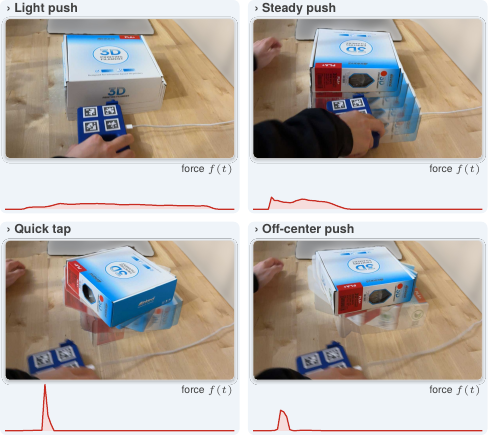}
  \captionof{figure}{\textbf{The person chooses varying pokes} in speed, location, and length.}
  \label{fig:pokes}
\end{minipage}\par\vspace{2pt}

\subsection{Hardware}
\label{sec:capture}
\begin{figure}[t]
\centering
\includegraphics[width=\linewidth]{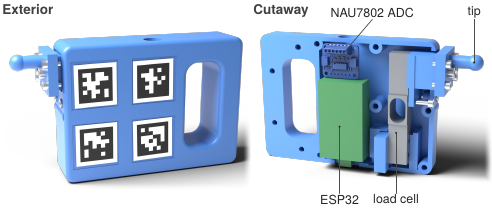}
\caption{\textbf{Low-cost single-axis force probe.} Parts: an Adafruit \SI{5}{kg} bar load cell, a NAU7802 ADC, an ESP32 microcontroller, and a 3D printed housing. (\cref{sec:capture}).}
\label{fig:probe}
\end{figure}

\begin{figure}[t]
\centering
\resizebox{\columnwidth}{!}{\raisebox{0pt}[147.71497pt][0pt]{\makebox[237.13576pt][l]{\hspace*{-2bp}\makebox[0pt][l]{\raisebox{-2bp}{\includegraphics{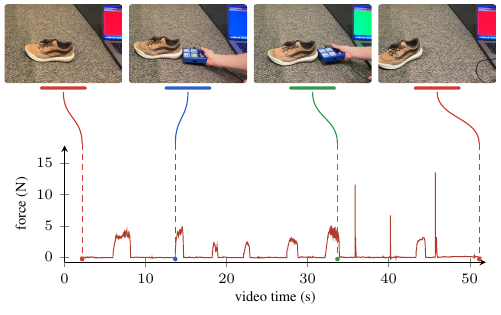}}}}}}
\caption{\textbf{Synchronizing video and force streams.}
We synchronize video time stamps with force probe readings via flashes on the laptop connected to the probe.}
\label{fig:force}
\end{figure}

To capture forces in pokes, we designed a poking tool which holds a bar load cell with a range of $\pm$\SI{5}{kg}, a 24-bit ADC that reads it at \SI{320}{Hz}, and an ESP32 that streams the readings to a laptop, all inside a 3D-printed housing (\cref{fig:probe}).
The load cell measures force at the contact tip, along the long axis of the probe. During each recorded session, printed AprilTags~\citep{olson2011apriltag,wang2016apriltag2} on the housing enable tracking of the probe pose in every frame, and the probe CAD then gives the contact point and the direction of the force.
Our experiments use an iPhone 16 Pro or an M4 iPad Pro for recording RGB video at \SI{60}{fps}, together with LiDAR depth through Record3D.
The laptop and the phone keep separate clocks, so the laptop screen flashes color sequences throughout a recording for synchronization between the force and camera streams (\cref{fig:force}, details in \cref{app:hardware}).

\subsection{Object tracking}
\begin{figure*}[t]
\centering
\includegraphics[width=\textwidth]{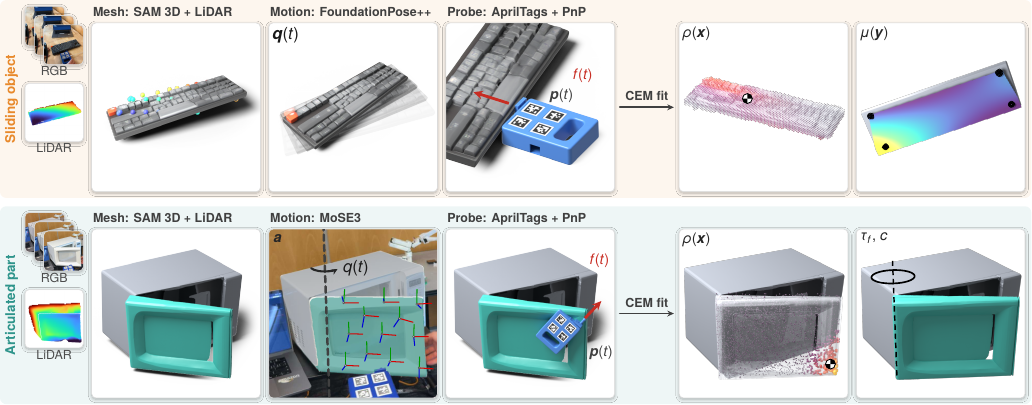}
\caption{\textbf{PokeBot Pipeline Overview.} We use RGB + LiDAR for tracking objects and the probe, then CEM for fitting $\theta$.}
\label{fig:tracking}
\end{figure*}

PokeBot combines monocular trackers with the phone's LiDAR depth to track object movement. We divide our tracking strategy according to the three types of objects involved in our trials: the probe, free sliding objects, and articulated objects (\cref{fig:tracking}).

\paragraph{Probe Tracking.}

In each video, we detect the visible tags and solve the probe pose from all their corners with PnP~\citep{collins2014ippe,terzakis2020sqpnp}.

\paragraph{Free Sliding Object Tracking.}
For a free sliding object, we first obtain its mesh using SAM~3D. SAM~3D takes one RGB photo and the LiDAR point map of the object. We then feed the SAM~3D mesh into FoundationPose++~\cite{wen2024foundationpose,foundationposepp2025}, which tracks the object across the whole video clip. We then apply further position refinements of the tracked object by minimizing the distance between the tracked mesh and the LiDAR depth. 

\paragraph{Articulated Object Tracking.}
Tracking articulated objects presents additional challenges as articulated objects must move subject to some constraint, whether that be a linear translation constraint imposed by a drawer rail or a rotational constraint brought by a door hinge. Articulated objects are also frequently occluded, such as when a drawer closes halfway, making whole-object tracking with FoundationPose++ challenging. Thus, for articulated objects, an agent first recovers the SAM~3D mesh and the axis of translation/rotation from the relative motion of the moving and fixed parts (details in \cref{app:tracking}). Then, instead of tracking the 3D pose of the whole object, we track the moving part and the fixed part with MoSE3~\cite{cheng2026mose3}, which gives every pixel a 3D track and a rigid motion.
MoSE3 works from monocular video, so we scale its depth to the LiDAR depth on the first frame $t_0$.
For a slide with axis direction $\vect{a}$, the joint value is the travel of the moving part along the axis,
\begin{equation}
q(t) = s\,\vect{a}^\top\big(\bar{\vect{x}}(t)-\bar{\vect{x}}(t_0)\big),
\end{equation}
where $\bar{\vect{x}}$ is the centroid of the moving part relative to the fixed part and $s$ is the LiDAR scale.
For a hinge, $q(t)$ is the median over the moving part's pixels of their rotation relative to the fixed part, measured about the hinge axis.

\paragraph{Probe Contact.}
Once we have the object motion $\vect{q}(t)$ and the probe pose $\mathbf{T}(t)$, we find the contact point $\vect{p}(t)$ in every frame where the load cell reads a force, by moving the probe tip along the probe axis until it meets the object mesh.

\subsection{Physics Identification}
\begin{figure}[t]
\centering
\includegraphics[width=\columnwidth]{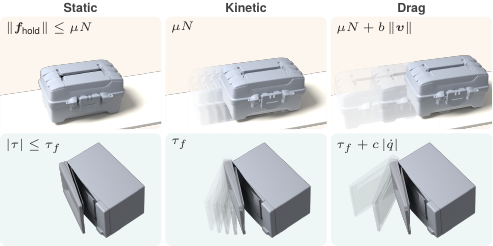}
\caption{\textbf{Friction and drag.} The terms of \cref{eq:coulomb,eq:joint} capture friction in three different regimes of object motions: at rest, slow motion, and fast motion.}
\label{fig:regimes}
\end{figure}

Given $\vect{q}$, $\vect{p}$ and the force at $\vect{p}$, we fit the physics in a JAX simulator, searching for the parameters $\theta$ whose simulated motion matches the tracked motion. Both sliding and articulated parts follow the same rigid-body equation of motion,
\begin{equation}
\mathbf{M}(\rho)\,\ddot{\vect{q}}=\mathbf{J}(\vect{q},\vect{p})^{\top}f\,\vect{a}-\vect{h}(\vect{q},\dot{\vect{q}};\mu,b),
\label{eq:dynamics}
\end{equation}
where $\mathbf{M}(\rho)$ is the inertia given by the mass distribution $\rho(\vect{x})$, $\mathbf{J}$ maps the probe force $f$ along its direction $\vect{a}$ at the contact point $\vect{p}$ onto $\vect{q}$, and $\vect{h}$ collects gravity and the contact friction with coefficient $\mu$ and drag $b$. The friction follows the Coulomb model of dry contact with a viscous drag (\cref{fig:regimes}),
\begin{equation}
\vect{f} =
\begin{cases}
-\mu N\,\dfrac{\vect{v}}{\|\vect{v}\|} - b\,\vect{v}, & \vect{v} \neq \vect{0},\\[4pt]
\vect{f}_{\mathrm{hold}},\quad \|\vect{f}_{\mathrm{hold}}\| \le \mu N, & \vect{v} = \vect{0},
\end{cases}
\label{eq:coulomb}
\end{equation}
where $\vect{v}$ is the sliding velocity at the contact and $N$ the normal load. Sliding objects and articulated objects then differ in how we parameterize their inertial and contact parameters. 

\begin{figure}[t]
\centering
\includegraphics[width=\columnwidth]{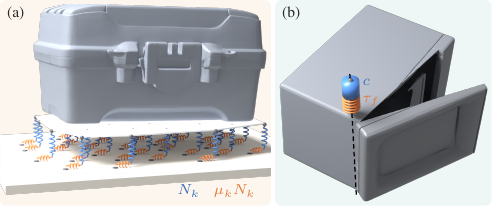}
\caption{\textbf{Contact models.} (a) Friction and normal force on the sliding object is modeled as 32 normal and tangential springs. (b) The joint of an articulated part has friction $\tau_f$ and damping $c$.}
\label{fig:physics}
\end{figure}

\paragraph{Sliding Object Physics.}
We model the inertial terms of a sliding object as a mass distribution function over its volume, $\rho(\vect{x})$, and its contact parameters as a friction map over its contact area, $\mu(\vect{y})$. To model contact friction in \cref{eq:coulomb}, we attach $K=32$ support points $\vect{y}_k$ on the object contact surface, picked by farthest-point sampling, each with sliding friction $\mu_k=\mu(\vect{y}_k)$. Each point is tied to an anchor on the desk by a spring and damper with $k = m\,\omega_0^2/K$ and $d = 2\,m\,\omega_0/K$, where $\omega_0$ is the natural frequency of the support springs. The spring's normal part gives the load $N_k$, and its tangential part gives the friction, capped at $\mu_k N_k$. The anchor stays fixed while the point sticks, and follows the point once the spring force reaches $\mu_k N_k$ (\cref{fig:physics}).

\paragraph{Articulated Object Physics.}
Articulated objects use the same $\rho(\vect{x})$, whereas the contact parameters for articulated objects are modeled as friction and damping at the joint. With one degree of freedom, the frictions along the axis collapse into one Coulomb friction torque $\tau_f$ at the joint (\cref{eq:coulomb}),
\begin{equation}
I\,\ddot q = \tau_{\mathrm{probe}} + \tau_g(q) - c\,\dot q - \tau_f,
\label{eq:joint}
\end{equation}
where $q$ is the joint coordinate, $I$ and $\tau_g$ are the inertia and gravity torque from $\rho(\vect{x})$, and $c$ is the joint damping.

\paragraph{Fitting.}
For a sliding object, $\theta$ holds $\rho(\vect{x})$, $\mu(\vect{y})$ and the drag $b$, and for an articulated part, $\theta$ holds $\rho(\vect{x})$, $\tau_f$ and $c$. We search for $\theta$ with the cross-entropy method (CEM)~\citep{rubinstein2004cem}, where each rollout starts a poke from its tracked state and replays the measured force $f(t)$ at $\vect{p}(t)$. For a sliding object, we measure the error on the object's own motion over short windows of $w=0.2$\,s to mitigate error accumulation across long poking windows. For each window starting at $t$, we compare the predicted relative pose $\hat T_\theta(t)^{-1}\hat T_\theta(t+w)$ of the rollout with the tracked relative pose $T(t)^{-1}T(t+w)$, which gives a slide error $e_s$ in mm and a turn error $e_r$ in degrees. The error of a poke is the median over its windows, $\tilde e_s/5\,\text{mm} + \tilde e_r/3^\circ$. For an articulated part, the error is the mean gap between the predicted and tracked joint coordinate, $|\hat q_\theta(t)-q(t)|$, scaled by the mean distance of the part's vertices from the joint axis, so that it is also in mm. The loss is the sum of the poke errors over the training pokes, and the fit returns its minimizer $\theta^\star$.

\begin{figure}[tb]
\centering
\includegraphics[width=\linewidth]{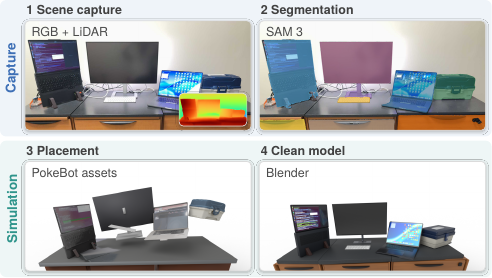}
\caption{\textbf{Scene reconstruction.} From one RGB + LiDAR capture, a VLM agent segments the objects, places our PokeBot assets in the scene, and rebuilds a clean model in Blender.}
\label{fig:scenes}
\end{figure}

\paragraph{Scene reconstruction.}
For multi-object scenes, we rebuild the whole scene in simulation from one RGB + LiDAR capture of the entire scene with an extension of the REST3D pipeline~\citep{ma2026rest3d}. A VLM agent lists the objects, segments each one with SAM~3, and arranges them in a support tree (\eg a keyboard on a desk). Then we place each object to fit the LiDAR points of the scene capture, and a physics-constrained search in simulation adjusts the poses until the scene is stable, with no floating or interpenetrating objects. Finally, the VLM agent rebuilds each object as a clean model in Blender, fitted to its scanned mesh and the LiDAR points, with each hinge and slide on its measured joint axis and no overlap between parts over the full joint range (\cref{fig:scenes}). 

\section{Vision-Only Baselines and Evaluations}
\label{sec:eval}
\begin{figure*}[t]
\centering
\includegraphics[width=\textwidth]{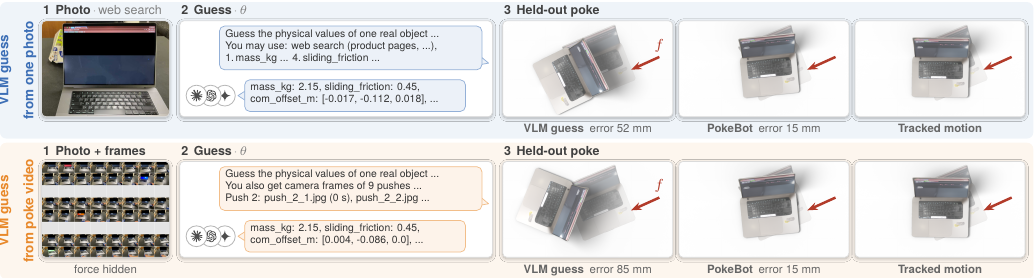}
\caption{\textbf{VLM baselines.} A VLM guesses $\theta$ from one photo (top) or from multiple frames of one poke (bottom). We replay each guess on a held-out poke and compare it with \method and the tracked motion.}
\label{fig:vlm}
\end{figure*}

\paragraph{Objects and baselines.}
We evaluate on 35 objects and articulated parts with 404 pokes in total: 21 free sliding objects such as keyboards, shoes, boxes and hand tools, and 14 articulated parts, namely 9 drawers, 4 hinged doors and lids, and 1 monitor that slides on its stand. We are motivated by the following questions:

\begin{enumerate}
    \item Do PokeBot assets predict the motion of held-out pokes better than commonly used simulator assets?
    \item Do PokeBot assets predict the motion of held-out pokes better than assets with VLM-guessed physics commonly used in existing real2sim pipelines~\citep{cai2026artisan,chen2026agenticreal2sim,ma2026rest3d,mao2025physworld}?
    \item Can VLM-guesses improve or surpass PokeBot fits when provided multiple frames from each poke video, i.e. interaction history?
    \item How much does force information matter for fitting $\theta$? Can we run the PokeBot pipeline with force information $f(t)$ absent from the fit? 
\end{enumerate}

\begin{figure*}[t]
\centering
\includegraphics[width=\textwidth]{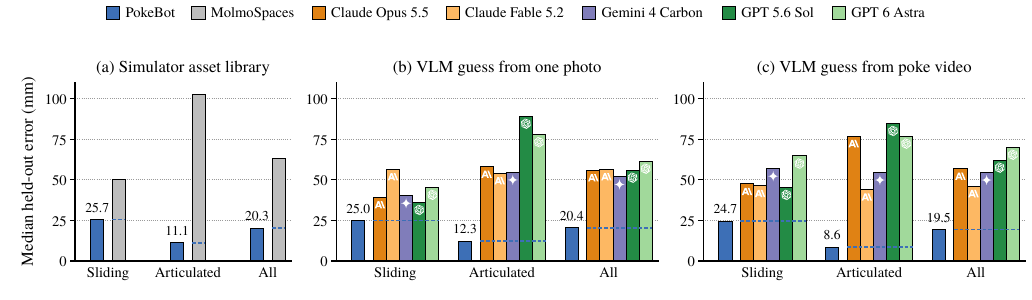}
\caption{\textbf{Held-out error of \method against a simulator asset library and VLM guesses.} Median held-out error in mm (lower is better). \textbf{(a)}~Values from a simulator asset library, 25 objects. \textbf{(b)}~VLM guess from one photo, 35 objects. \textbf{(c)}~VLM guess from the photo and poke video frames, 34 objects. Exact values are in \cref{tab:vlm_values}.}\label{fig:vlm_bars}
\end{figure*}

\paragraph{PokeBot baseline.}
For each object, we hold out every poke on that object once and fit $\theta$ on the remaining pokes. We then replay the measured force $f(t)$ of the held-out poke at $\vect{p}(t)$ with the fitted $\theta$, and report the median error between the predicted and tracked motion (\cref{fig:vlm_bars}).

\paragraph{Comparison against simulator assets.}
A common source of simulator object physics parameters, $\theta$, is from public simulator asset libraries. We compare against MolmoSpaces~\citep{kim2026molmospaces}, a public library of more than 130{,}000 object assets. For each object, we pick the asset of the same category with the nearest size and take its mass, its contact friction and, for an articulated part, its joint values (details in \cref{app:eval}). 34 of the 35 objects have a match. With the library values, 9 of these objects do not move under the measured force. On the other 25, library assets predict held-out pokes with a median error of 63.0\,mm, against 20.3\,mm for \method (\cref{fig:vlm_bars}), and the gap holds for sliding objects (50.2\,mm against 25.7\,mm) and articulated parts (102.5\,mm against 11.1\,mm).

\paragraph{Comparison against VLM with single frame input.}
Our second comparison is with VLMs that guess $\theta$ from a single photo of the object (\cref{fig:vlm}). These VLMs may also search the web for product data. PokeBot predicts held-out pokes with a median error of 20.4\,mm, against 51.9\,mm to 61.6\,mm for the five VLMs (\cref{fig:vlm_bars}). The gap is largest on articulated parts, at 12.3\,mm against 54.2\,mm for the best VLM tested. 

\paragraph{Comparison against VLM with video input.}
We next give the VLM frames from the poke videos in addition to the photo, so that it sees how the object moves under each poke. We hide every third poke of each object from the VLM and evaluate both our method and VLMs on these hidden pokes. PokeBot predicts the hidden pokes with a median error of 19.5\,mm, against 46.3\,mm to 70.2\,mm for the five VLMs (\cref{fig:vlm_bars}). With the video, the VLM's guesses barely improve: the guessed friction moves by a median factor of 1.27 and stays about 3.5 times the fitted value. This suggests that without force, a short slide does not tell a VLM whether the object is heavy, has high friction, or was pushed lightly.

\paragraph{PokeBot fit without force.}
To test the importance of force, we fit $\theta$ with the full pipeline but hide $f(t)$. We then evaluate this $\theta$ on held-out pokes with the measured force. Without force, the median held-out error rises from 20.4\,mm to 75.2\,mm. In particular, without force, the fitted terms are also far less stable: when a different poke is held out, the friction force changes by a factor of 8.7, against 2.9 with force, and the friction coefficient by 7.9, against 3.1.

\section{Robot Evaluations}
\label{sec:robots}
\begin{figure*}[t]
\centering
\includegraphics[width=\linewidth]{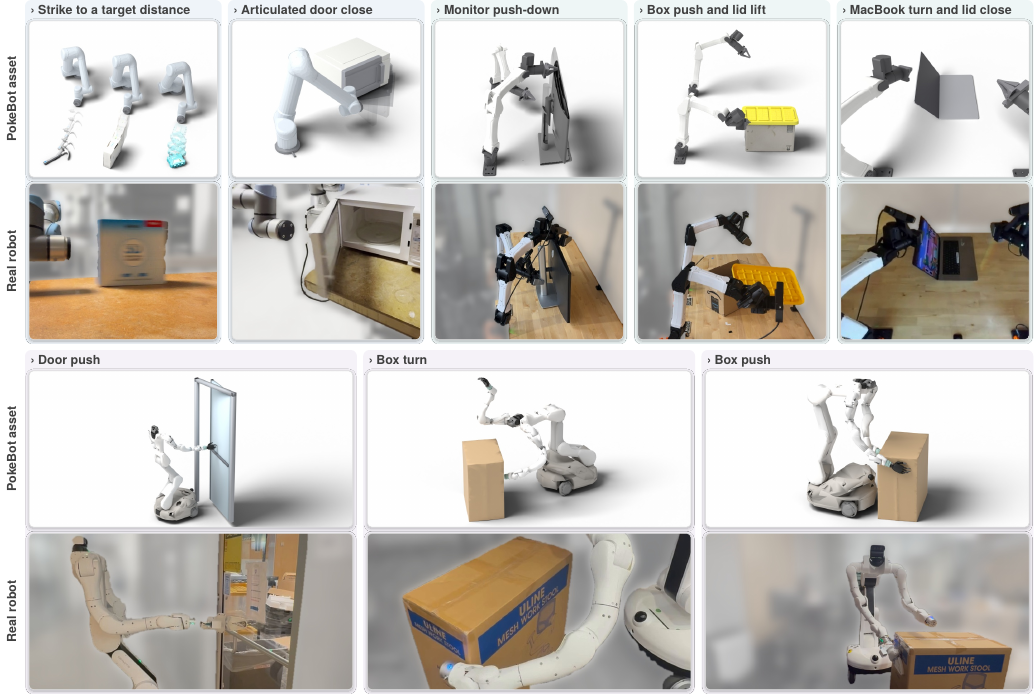}
\caption{\textbf{Robot experiments.} Real robot experiments that use \method assets during planning.}
\label{fig:robots}
\end{figure*}

We next test whether the identified $\theta$ is useful for use in home robot tasks, motivated by the question of whether or not \method assets can help robots plan safe actions and forces in simulation before deploying in the real world. We demonstrate this usefulness across learned, planned, and re-targeted policies. \Cref{app:robots} gives the setup and the full results of each robot experiment.

\begin{figure}[t]
  \centering
  \includegraphics[width=\columnwidth]{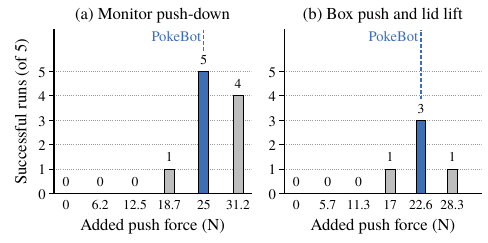}
  \caption{\textbf{Task success on two YAM tasks.} Successful runs out of 5 at each added push force for the monitor push-down (a) and the box push and lid lift (b), with a dashed line at the \method force.}
  \label{fig:yam_sweeps}
\end{figure}

\paragraph{Pushing with a learned policy.}
Learning-based methods like vision-language-action (VLA) models have risen in popularity. VLAs typically output joint kinematics~\citep{black2024pi0,black2025pi05,fang2026molmoact2} and leave the exerted force to a low-level controller. An arbitrarily large push would move the object, but it is unsafe for a fragile screen or a nearby person, so the useful quantity is the lightest force that completes the task. We test whether a \method asset can supply this force. We have two YAM arms run a fine-tuned policy~\citep{fang2026molmoact2} on two tasks: pushing a monitor screen down its stand, and pushing a box before lifting its lid. In each task, we sample in simulator the feedforward force needed for the YAM arms to push down the \method asset. We then apply the sampled feedforward force at 0\%, 25\%, 50\%, 75\%, 100\%, and 125\% respectively (\cref{fig:yam_sweeps}). The \method force is close to the lightest force that works: at half of it or less, the screen moves at most 6\,mm and the box at most 40\,mm in all 30 runs, while at three quarters of it or more, the screen moves 47 to 93\,mm and the box 127 to 253\,mm in 28 of 30 runs. In the case of the monitor trial, the 125\% \method feedforward force caused the arm to slide off the monitor instead of pushing it down, whereas in the case of the box pushing trial, the 125\% \method feedforward force caused the box to overturn and enter unrecoverable poses. 

\begin{figure}[t]
  \centering
  \includegraphics[width=\columnwidth]{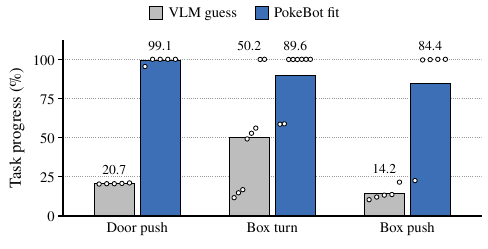}
  \caption{\textbf{DexMate task progress.} Percentage of planned end-effector travel before the robot stops due to force safety filter, with the force limit taken from a VLM guess and from the \method fit. Circles denote each individual run.}
  \label{fig:dexmate_progress}
\end{figure}

\paragraph{Force expectations for a home robot.}
A home robot often cannot see what is inside a box or behind a door. It must know how much force a push should take, so that it can stop when something is wrong, such as an obstacle that blocks the box or a person behind the door. In simulator with the \method asset, we plan three tasks on the DexMate Vega robot~\cite{dexmate_vega}: pushing a door, turning a box, and pushing a box (\cref{fig:robots}). We then set the force limit on the robot based on the \method simulator planner readout and also a VLM's inferred force limit. With the \method force limit, the robot finishes 15 of 18 runs, and its hand travels 84 to 99\% of the full travel on average. With the VLM limit, it finishes 2 of 18 runs and travels 14 to 50\% (\cref{fig:dexmate_progress}). This result suggests that VLMs can be overly cautious when inferring the mass/friction effects of heavy objects like doors and boxes, which leads to conservative force filters that hinder task completion. \method assets plan these pushes much closer to the actual force required without overshooting, shown by some of the partially successful rollouts planned on \method forces.

\paragraph{Retargeting a human demonstration.}
Finally, we test a full real2sim2real loop, in which the whole robot motion is produced in simulation. A person turns a MacBook by 90$^\circ$ on a desk and closes its lid. We retarget this demonstration to two YAM arms entirely in simulation on the \method asset, with pokes that reproduce the demonstrated motion of the base and the lid. The resulting motion runs on the real robot zero-shot, and reproduces the turn and the lid close (\cref{fig:robots}).

\section{Finding: where a VLM guess is enough}
\label{sec:finding}
Not every robot task needs a $\theta$ fitted from force interaction. In \cref{tab:coast}, we observe that a guess from one photo is far from \method while an object is being pushed, and close to it while the object slides without external force. We test the second part of this observation on a robot with strikes, because after a short impact the object's displacement mostly happens in the coasting region.
A UR5 end-effector strikes a hammer, a box and a tool case once, so that each slides a target distance between 0.3 and 1.3 body lengths (\cref{app:robots}). After the end-effector leaves the object, a strike is a pure free slide.
We use 28 strikes (10 hammer, 10 box, 8 tool case).
Each strike is replayed in simulation from the tracked pose and velocity of the object at the release, under the friction law of \cref{eq:law_full}, once with one \method fit of each object and once with the one-photo guess of each VLM of \cref{tab:vlm_values}.
The error is the absolute difference between the simulated and the tracked slide.

\begin{table}[!htb]
\centering
\small
\setlength{\tabcolsep}{4pt}
\fitcol{\begin{tabular}{@{}l rrrr@{}}
\toprule
Source of $\theta$ & Hammer & Tool case & Box & All \\
\midrule
Claude Opus 5.5 & 13.8 & \textbf{6.8} & 36.5 & 17.4 \\
Claude Fable 5.2 & \textbf{4.3} & 9.0 & 8.9 & 7.0 \\
Gemini 4 Carbon & 5.9 & 9.1 & \textbf{6.3} & \textbf{6.3} \\
GPT 5.6 Sol & 16.1 & 9.1 & 15.6 & 13.7 \\
GPT 6 Astra & 15.8 & 9.1 & 9.4 & 12.6 \\
\rowcolor{pbtint}\method & 11.3 & 9.0 & 33.0 & 13.9 \\
\bottomrule
\end{tabular}}
\caption{Median slide error (mm, lower is better) when the 28 recorded UR5 strikes are replayed in simulation from the tracked release state, for VLM guesses from one photo and for \method.}
\label{tab:strike_replay}
\end{table}

As \cref{eq:coast} predicts, a guess from vision is enough for the free slide (\cref{tab:strike_replay}): the mass cancels while the object coasts, and the sliding friction that remains can be estimated from the surface material. Over all strikes, every source is within 6 to \SI{17}{mm} of the tracked slide, and \method lies inside this range with \SI{13.9}{mm}. A fitted $\theta$ thus matters most when the robot must stay in contact and press with the right force, as shown in our robot trials above where the robot remains in contact with the \method objects throughout manipulation.

\section{Conclusion}
We presented \method, which shows that a handheld force probe plus single-view phone capture on object interaction is sufficient for generating physics-ready simulation assets and scenes. Our capture hardware adds about \probecost{} to a consumer phone or tablet, against about US\$6,500 to 7,400 for the closest force-capture setup. Across 21 sliding objects on different surfaces and 14 articulated parts in home scenes, \method outperforms state-of-the-art vision-only methods for predicting held-out object interactions, and reduces the interaction motion prediction error on unseen pokes by 58--72\% compared with VLM guesses. We further demonstrate downstream compatibility of \method generated assets for robot planning in 129 real rollouts on three robots. With the push force planned on a \method asset, a learned policy completes 8 of 10 contact-rich runs, against 0 of 10 without it. With a force limit from a \method asset, a home robot finishes 15 of 18 runs, against 2 of 18 with a limit from a VLM guess. We even show that \method assets can be directly used for planning and zero-shot real2sim2real execution.

\paragraph{Limitations and future work.}
Although \method is a cheap, scalable, and accessible framework for obtaining assets that are ready for interaction physics, it still has some limitations. Our current friction formulation is simple, to keep the method general across all of our objects: Coulomb friction with a velocity-dependent drag. Thus, it cannot model richer contact behaviors such as rolling, tipping or stick-slip, and extending it is a natural next step. Furthermore, due to the complexity and the different formulation required to model deformable objects, \method does not yet handle them. However, the same idea should also work there, where the force of a poke can constrain stiffness in the way it constrains friction with rigid bodies.

\section*{Acknowledgements}
We are grateful to the members of the B$^3$ Lab and the Sci-Phy Lab for their insights. We thank DexMate for generously providing the Vega robot used in our home-robot experiments.

\FloatBarrier %

{
    \small
    \bibliographystyle{unsrtnat}
    \bibliography{refs}
}

\appendix
\crefalias{section}{appendix} %

\section{Probe hardware and synchronization}
\label{app:hardware}
\begin{figure}[!htb]
\centering
\includegraphics[width=\columnwidth]{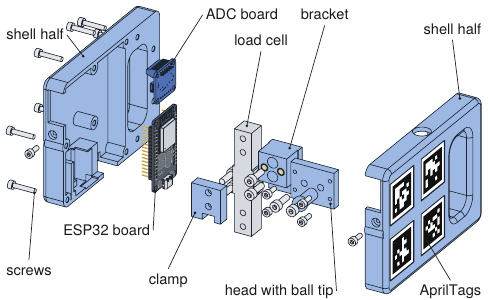}
\caption{\textbf{Exploded view of the probe.} The entire probe consists of off-the-shelf electronics and 3D printed parts.}
\label{fig:probe_exploded}
\end{figure}

\paragraph{Parts.}
The probe (\cref{fig:probe}) holds an Adafruit 4541 bar load cell rated for \SI{5}{kg}~\citep{adafruit4541}, an NAU7802 24-bit ADC (Adafruit 4538)~\citep{adafruit4538} connected to the four-wire bridge of the cell, and an ESP32 microcontroller~\citep{espressif_esp32}.
The housing is 3D printed in seven parts (\cref{fig:probe_exploded}), among them two shell halves, a bracket and a clamp that hold the cell, and an exchangeable head. The exchangeable head is designed so that one can switch it out easily from a probe (common configuration) to other configurations like a hook, which is useful for pulling on things like drawers.
M3 and M4 screws with heat-set inserts close the two halves of the housing.
The entire probe assembly is around \SI{288}{g}, all fitted in a compact form factor of $124\times32\times\SI{90}{mm}$ with an ergonomic closed handle loop.
The probe streams the load cell over Bluetooth Low Energy to the laptop.

\paragraph{Assembly.}
The seven housing parts print in about three hours on a consumer desktop 3D printer (Bambu Lab P1)~\citep{bambulab_p1}.
Wiring takes minimal time since there are only 4 wires to connect between the ADC board and the ESP32, and an additional 4 wires to solder between the load cell and the ADC. Once everything is connected, screwing the entire probe together then takes about 15 minutes. In our experience, assembling the entire probe the first time with no experience took approximately 20 minutes.

\paragraph{Load cell and ADC.}
The load cell outputs analog signals, which is why we require an analog-to-digital converter (ADC) between the load cell and the ESP32 board. The ADC runs at gain 128 with \SI{3.0}{V} bridge excitation from its internal regulator and converts at \SI{320}{samples/s}.
The firmware stamps each sample on the microsecond clock of the board, within about \SI{0.2}{ms} of the conversion.
A host program maps the board clock to the laptop clock with a linear fit.

\paragraph{April tags.}
Eight printed AprilTags of family 36h11~\citep{olson2011apriltag,wang2016apriltag2} sit in \SI{0.4}{mm} pockets, four on each side of the housing in a $2\times2$ grid.

\begin{figure}[!htb]
\centering
\includegraphics[width=\columnwidth]{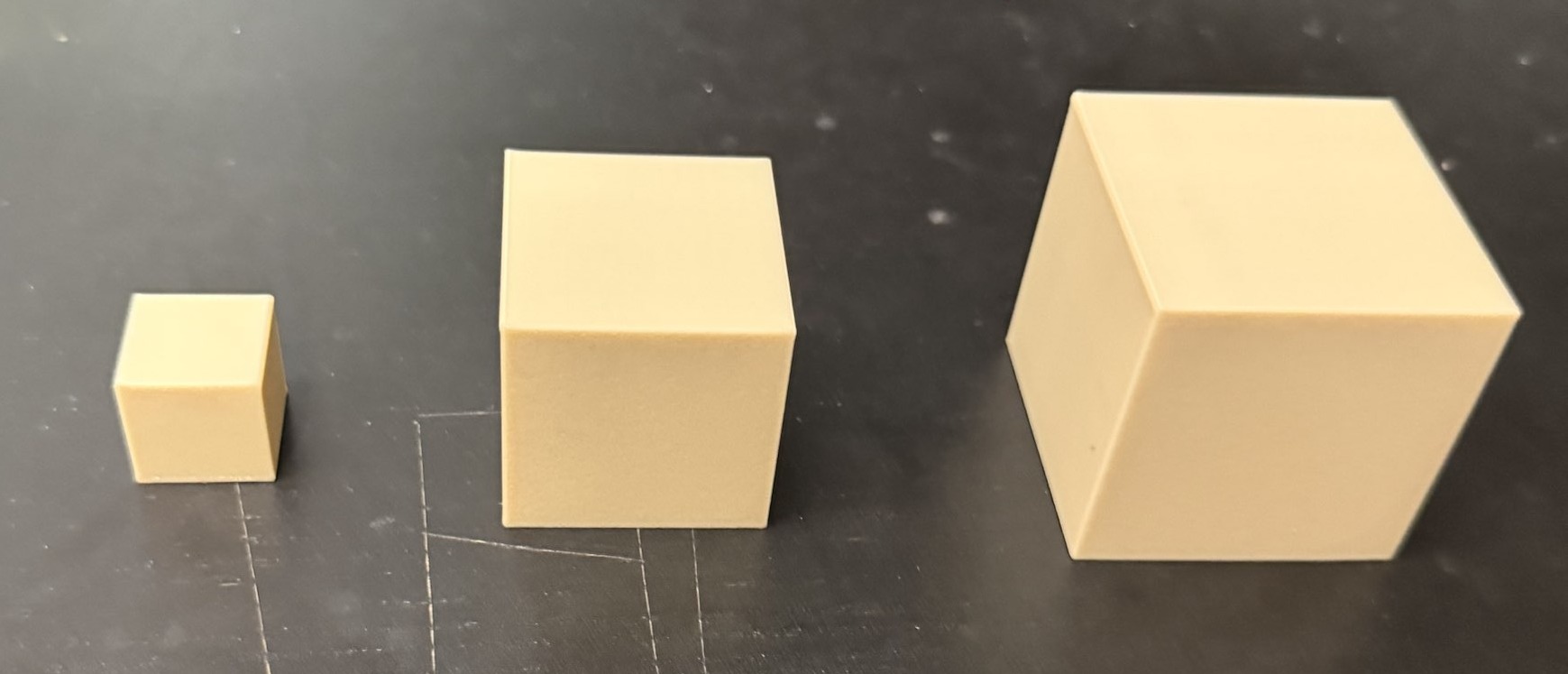}
\caption{\textbf{Calibration weights.} Three 3D printed cubes of different known masses calibrate the scale of the load cell.}
\label{fig:calib_cubes}
\end{figure}

\paragraph{Load cell calibration.}
The load cell is tared at the start of each session, and the scale of the load cell is calibrated with three 3D printed weights (\cref{fig:calib_cubes}) by placing each weight on the load cell with the tool sitting upright. We repeat these calibrations from time to time to address drift caused by temperature changes and general wear.

\paragraph{Synchronization.}
Video-force synchronization is an important consideration of the PokeBot pipeline since the phone/tablet recording video is not connected to the ESP32 recording force.
The laptop that records the force from the ESP32 thus links the two clocks, because the phone can film its screen.
About once a second, the laptop pairs its own clock with the ESP32 clock, and a linear fit converts between the two.
The laptop screen flashes red, blue or green at the start, at the end and every few seconds during each recording, and the laptop logs the time of each flash on the ESP32 clock.
We detect the same flashes in the video, pair each one with its logged time, and take the median of the time differences as the offset between the video and force clocks (\cref{fig:force}).
\section{Tracking details}
\label{app:tracking}
\paragraph{Probe pose from AprilTags.}
The probe pose $\mathbf{T}(t)$ comes from three steps.
\emph{(i) Tag pose.} OpenCV~\citep{bradski2000opencv} detects the tags in every frame, and we solve for pose as one PnP problem over the corners of all visible tags (IPPE~\citep{collins2014ippe} or SQPnP~\citep{terzakis2020sqpnp}); when close solutions come up, we use LiDAR and previous frame information to further disambiguate.
\emph{(ii) Pose check.} We simultaneously run a FoundationPose++~\citep{foundationposepp2025} track of the probe, conditioned on its CAD geometry. This track is used where it agrees with the tag pose, and the tag pose acts as a necessary check on it because the probe shell is nearly symmetric, and the tracker alone can turn it front to back in ill-posed situations. We throw out tracking frames where the tracked tip lies more than \SI{30}{mm} from the tag-pose tip, and use the tag pose there instead.
\emph{(iii) Pose repair and contact detection.} Spikes in probe tracking are removed, and these short gaps are filled via interpolation of probe poses in neighboring frames. In addition, since contact events are precise and hard to resolve via vision alone, FoundationPose++ does not always reliably show exact contact between the probe mesh and the object mesh during contact. Thus, we use load cell force events as a proxy to establish contact: when the load cell reads a force, we move the probe mesh along the force axis until the tip touches the object mesh.

\paragraph{Sliding objects.}
\emph{Mesh.} SAM~3D~\citep{sam3dteam2025sam3d} builds the mesh of each sliding object from one RGB frame and its LiDAR point map. To further refine the mesh obtained from SAM~3D, we fit its pose and scale to the LiDAR depth. Sliding objects also have to rest on a desk plane, which we obtain by fitting a support plane to the LiDAR point cloud.
\emph{Tracking.} FoundationPose++~\citep{wen2024foundationpose,foundationposepp2025} tracks the mesh through the RGB-D video.
In each frame, we refine the FoundationPose++ position by iterative closest point~\citep{besl1992icp} between the posed mesh and the LiDAR points inside the object mask.
We also impose a support plane constraint: if the refined mesh falls below the plane found in the previous step, we lift it such that it stops penetrating the support plane. 
\emph{Smoothing.} When the load cell reads no force and the mask is still, the object is held at one pose on the desk.
Each motion between two rests is smoothed on its own, and outlier frames are replaced by interpolation.

\paragraph{Articulated parts.}
For each articulated part we need its joint axis and its joint value $q(t)$, the drawer travel or the door angle.
The joint axis comes from an asset library when one is available; otherwise a VLM agent reconstructs it by iteratively running solvers on tracked points.
Once we have identified the joint axis, in each recorded articulation clip, MoSE3~\citep{cheng2026mose3} tracks the moving and the fixed part in 3D, and we solve for joint value $q(t)$ as the motion of the moving part relative to the fixed part along the slide or around the hinge, with the LiDAR depth providing the metric scale.

\paragraph{Probe contact.}
Due to small noises in load cell reading coming from the human hand moving in between takes, we threshold the start of a contact to when the load cell reads more than \SI{0.3}{N}, and end the contact when the probe reading drops below \SI{0.15}{N}.

\paragraph{Poke windows.}
When fitting for $\theta$, a poke window starts \SI{0.2}{s} before a contact opens and ends when the object stops moving, a hand touches it, the next contact opens, the track has a gap, or \SI{3}{s} pass after the release.
A poke that moves the object less than \SI{5}{mm} and 2$^\circ$ is dropped because FoundationPose++ pose tracking is noisy at this scale.

\section{Physics model and fit details}
\label{app:physics}
\paragraph{Contact model.}
A sliding object rests on $K=32$ support points selected by farthest-point sampling~\citep{eldar1997fps} on its lowest convex hull.
A stiff spring at each point gives the force $N_k$ with which that point presses on the desk, so the weight spreads over the base.
Each point sticks in place until the sideways force exceeds its friction limit $\mu_k(s)\,N_k$ (\cref{eq:starting}), and then slides.
The simulator steps at \SI{1}{ms}.

\paragraph{Values of a sliding object.}
For a sliding object, its density map is $\rho(\vect{x}) \propto \exp(\vect{a}^\top\vect{x} + \vect{x}^\top\mathbf{B}\vect{x})$ over the volume of the SAM~3D mesh, scaled to the mass $m$ (10 values).
The friction map for a sliding object is $\mu(\vect{y}) = \exp(b_0 + \vect{b}^\top\vect{y} + \vect{y}^\top\mathbf{C}\vect{y})$ over the base plane of the object (6 values). 
The ratio $r\ge1$ of starting to sliding friction, the changeover speed $v_s$ and the drag $b$ complete the 19 values that describe each sliding object.
The fitted density and friction maps provide a compact physical model for predicting interactions within the motion regimes that the pokes cover.

\paragraph{Values of an articulated part.}
Articulated parts are built from two joint types.
A translational axis, such as a drawer, moves one body along its axis, with a moving mass, the damping $c$, and starting and sliding friction just like on a sliding object.
A rotational axis, such as a door or a lid, follows \cref{eq:joint}, with the same friction and the density field above.
A part with several degrees of freedom combines these joints: the desktop monitor we fit, for example, is a slide that carries a rotational joint.

\paragraph{Search.}
The search for physics parameters, $\theta$, on each PokeBot asset starts from 64 random value sets.
Each CEM iteration~\citep{rubinstein2004cem} draws 64 new sets from a normal distribution fitted to the 8 best so far, for at most 300 iterations, and stops early when the loss no longer improves.
Every search runs with three seeds, and the seed with the lowest training loss gives the fitted values.
On one NVIDIA RTX PRO 5000 GPU, a search takes a median of 7.5\,min (3 to 45\,min over the objects), and the time grows with the number of pokes.

\paragraph{Loss.}
The search minimizes the loss of \cref{sec:method}, summed over all pokes used in the fit.

\section{Evaluation protocol}
\label{app:eval}
\begin{table*}[p]
\centering
\small\setlength{\tabcolsep}{4pt}
\begin{tabular}{@{}l rrr rrr rrr@{}}
\toprule
 & \multicolumn{3}{c}{MolmoSpaces (25 objects)} & \multicolumn{3}{c}{One photo (35 objects)} & \multicolumn{3}{c}{Poke video (34 objects)} \\
\cmidrule(lr){2-4}\cmidrule(lr){5-7}\cmidrule(lr){8-10}
Source of $\theta$ & Sliding & Articulated & All & Sliding & Articulated & All & Sliding & Articulated & All \\
\midrule
\method & \textbf{25.7} & \textbf{11.1} & \textbf{20.3} & \textbf{25.0} & \textbf{12.3} & \textbf{20.4} & \textbf{24.7} & \textbf{8.6} & \textbf{19.5} \\
MolmoSpaces & 50.2 & 102.5 & 63.0 & -- & -- & -- & -- & -- & -- \\
Claude Opus 5.5 & -- & -- & -- & 39.4 & 58.2 & 56.1 & 47.6 & 77.1 & 57.0 \\
Claude Fable 5.2 & -- & -- & -- & 56.7 & 54.2 & 56.7 & 46.3 & 44.2 & 46.3 \\
Gemini 4 Carbon & -- & -- & -- & 40.3 & 54.7 & 51.9 & 57.0 & 54.6 & 54.6 \\
GPT 5.6 Sol & -- & -- & -- & 36.2 & 89.4 & 56.1 & 45.5 & 84.9 & 62.3 \\
GPT 6 Astra & -- & -- & -- & 45.5 & 78.0 & 61.6 & 64.8 & 77.1 & 70.2 \\
\bottomrule
\end{tabular}
\caption{Median held-out error (mm) of each source of $\theta$, the exact values of \cref{fig:vlm_bars}.}
\label{tab:vlm_values}
\end{table*}

\begin{table*}[p]
\centering
\scriptsize
\setlength{\tabcolsep}{3pt}
\renewcommand{\arraystretch}{0.9}
\begin{tabular}{@{}llllll@{}}
\toprule
Object & Category & Asset & Mass (kg) & Friction & Damping \\
\midrule
\multicolumn{6}{@{}l}{\textit{Sliding objects}} \\
3M tape & adhesive tape & 38ca6921 & 0.1 & 0.9 & -- \\
Apple keyboard & keyboard & 632fe788 & 0.4 & 0.9 & -- \\
Mechanical keyboard & mechanical keyboard & 888db008 & 1.2 & 0.9 & -- \\
Mechanical keyboard, wooden table & mechanical keyboard & 888db008 & 1.2 & 0.9 & -- \\
Barbecue bottle & bottle & f0b276f1 & 0.1 & 0.9 & -- \\
Brown shoe & shoe & 8f48b86d & 0.5 & 0.9 & -- \\
Grey shoe & shoe & 62ade07d & 0.5 & 0.9 & -- \\
Hammer$^\ast$ & hammer & 6b6c4fd4 & 0.8 & 0.9 & -- \\
Scissors$^\ast$ & scissors & 05a12bc9 & 0.1 & 0.9 & -- \\
Toolbox & toolbox & 3e5ec52a & 3 & 0.9 & -- \\
Tool case$^\ast$ & toolbox & 3e5ec52a & 3 & 0.9 & -- \\
MacBook base & laptop & 8acac68b & 1.5 & 0.9 & -- \\
MacBook, wooden table$^\ast$ & laptop & 8acac68b & 1.5 & 0.9 & -- \\
Laptop with two stands & laptop & Laptop\_14 & 2.3 & 0.9 & -- \\
Heavy box & cardboard box & 3ddf4873 & 0.5 & 0.9 & -- \\
JLCPCB box$^\ast$ & cardboard box & 2a691d83 & 0.2 & 0.9 & -- \\
PLA box & cardboard box & f2fb925c & 0.5 & 0.9 & -- \\
PLA+ filament box & cardboard box & 2a691d83 & 0.2 & 0.9 & -- \\
Charging deck$^\ast$ & charging station & 992309af & 1.5 & 0.9 & -- \\
Headphone case$^\ast$ & case & ce3a1d10 & 0.5 & 0.9 & -- \\
Stack of books & books & 975887da & 1.5 & 0.9 & -- \\
\midrule
\multicolumn{6}{@{}l}{\textit{Articulated parts}} \\
Desk drawer, left top & drawer & Dresser\_213\_1\_mesh & 7.05 & 2\,N & 0.1\,N\,s/m \\
Desk drawer, left middle & drawer & Dresser\_213\_1\_mesh & 7 & 2\,N & 0.1\,N\,s/m \\
Desk drawer, left bottom & drawer & Fridge\_4 & 0.342 & 0.1\,N & 0.1\,N\,s/m \\
Desk drawer, right top & drawer & Fridge\_29\_mesh & 0.235 & 0.1\,N & 0.1\,N\,s/m \\
Desk drawer, right middle & drawer & Fridge\_29\_mesh & 0.235 & 0.1\,N & 0.1\,N\,s/m \\
Desk drawer, right bottom & drawer & Fridge\_29\_mesh & 0.235 & 0.1\,N & 0.1\,N\,s/m \\
Desk drawer, middle & drawer & Dresser\_315\_1 & 4.19 & 2\,N & 0.1\,N\,s/m \\
Kitchen drawer, top left & drawer & Coffee\_Table\_315\_1 & 4.46 & 1.2\,N & 0.1\,N\,s/m \\
Kitchen drawer, left bottom & drawer & Desk\_305\_1 & 16.1 & 2\,N & 0.1\,N\,s/m \\
Kitchen cabinet door & cabinet door & IKEACabinet\_1 & 13 & 0\,N\,m & 1.7\,N\,m\,s \\
Kitchen microwave door$^\ast$ & microwave door & Microwave\_29 & 1.12 & 2\,N\,m & 1\,N\,m\,s \\
Free-swing microwave door$^\ast$ & microwave door & Microwave\_29 & 1.12 & 2\,N\,m & 1\,N\,m\,s \\
MacBook lid & laptop lid & Laptop\_28\_mesh & 0.191 & 0.5\,N\,m & 0.1\,N\,m\,s \\
Desk monitor & monitor & no match & -- & -- & -- \\
\bottomrule
\end{tabular}
\caption{\textbf{Simulator asset baseline.} We find the closest object to our PokeBot assets in MolmoSpaces \cite{kim2026molmospaces}, an open-source asset library with object physics labels. Sliding objects use the mass annotation of the asset and the contact friction of its MJCF file (0.9 for every matched asset). Articulated parts use the moving-part mass, joint friction and joint damping of the matched MJCF joint, in MuJoCo units. A joint friction of 0 is replaced by $10^{-5}$\,N\,m, the smallest value our simulator accepts. $^\ast$With these values the object does not move in simulation (median simulated travel under 5\,mm, or under 1$^\circ$ for a hinge), so we do not count it in the median error of this baseline.}
\label{tab:assetlib}
\end{table*}

\paragraph{Hold-out.}
We identify task-relevant physical parameters by fitting observed interactions, and assess the resulting assets through held-out motion prediction and downstream robot execution (\cref{app:robots}). For the held-out prediction, every poke of an object is held out once, and the fit on the other pokes predicts the held-out poke from its tracked start with the recorded force.
The simulation of a held-out poke starts once, at the tracked pose at the start of the poke window, and then runs through the whole window with no correction from the track.
For a sliding object with mesh vertices $\vect{v}_i$, $i=1,\ldots,N$, we compare how far each vertex has moved since the first frame $t_0$ of the window, $\Delta\hat{\vect{z}}_i(t)=\hat T_\theta(t)\vect{v}_i-\hat T_\theta(t_0)\vect{v}_i$ in the simulation and $\Delta\vect{z}_i(t)=T(t)\vect{v}_i-T(t_0)\vect{v}_i$ in the track.
The error of a poke is the mean distance between the two over the vertices and over all frames $\mathcal{T}$ of the window,
\begin{equation}
e=\frac{1}{|\mathcal{T}|\,N}\sum_{t\in\mathcal{T}}\sum_{i=1}^{N}\bigl\lVert\Delta\hat{\vect{z}}_i(t)-\Delta\vect{z}_i(t)\bigr\rVert ,
\label{eq:heldout}
\end{equation}
so it counts translation and rotation together, in mm.
For an articulated part, the error is the mean gap between the simulated and the tracked joint value over the window, expressed in mm as in \cref{sec:method}.
The score of an object is the median error over its held-out pokes, and we report the median of these scores over the objects.

\paragraph{Objects.}
\Cref{tab:app_objects} lists the 35 objects and articulated parts with their 404 pokes.
The load cell reads a force for a median of \SI{1.0}{s} per poke, and the median poke window (\cref{app:tracking}) is \SI{1.5}{s} long.

\paragraph{Asset library baseline.}
For each object, we take the MolmoSpaces~\citep{kim2026molmospaces} asset of the same category (for an articulated part, the same joint type) that is nearest in size (\cref{tab:assetlib}).
A sliding object takes the mass and the friction coefficient of the asset, and an articulated part takes its moving mass, joint friction and joint damping.
We then simulate every poke with these values, using the same mesh, simulator, poke windows and measured force as \method.
The desk monitor has no match in the library.

\begin{table}[H]
\centering
\footnotesize
\fitcol{\begin{tabular}{@{}l l r@{}}
\toprule
Object & Type & Pokes \\
\midrule
Mechanical keyboard on the wooden table & sliding & 18 \\
Apple keyboard & sliding & 9 \\
JLCPCB box & sliding & 10 \\
PLA box on the UR desk & sliding & 11 \\
Mechanical keyboard & sliding & 16 \\
Grey shoe & sliding & 10 \\
Brown shoe & sliding & 10 \\
Tool case on the UR desk & sliding & 10 \\
Hammer on the UR desk & sliding & 12 \\
PLA+ filament box & sliding & 20 \\
Stack of books & sliding & 20 \\
Barbecue bottle & sliding & 13 \\
Charging deck & sliding & 20 \\
Headphone case & sliding & 12 \\
Laptop with two stands & sliding & 8 \\
MacBook on the wooden table & sliding & 11 \\
MacBook base & sliding & 13 \\
Scissors & sliding & 20 \\
3M tape & sliding & 14 \\
Toolbox & sliding & 7 \\
Heavy box & sliding & 18 \\
\midrule
Desk drawers (7) & drawer & 55 \\
Kitchen drawers (2) & drawer & 17 \\
Top left cabinet door & hinge & 10 \\
Kitchen microwave door & hinge & 5 \\
Free-swing microwave door & hinge & 9 \\
MacBook lid & hinge & 9 \\
Desk monitor & slide and rotation & 17 \\
\midrule
Total (21 sliding, 14 articulated) & & 404 \\
\bottomrule
\end{tabular}}
\caption{The 35 evaluation objects and articulated parts with their number of pokes.}
\label{tab:app_objects}
\end{table}

\paragraph{Fit without force.}
This fit uses the same pipeline and the same pokes, but the simulation receives no load-cell force.
Instead, the tracked probe tip pushes the simulated object wherever it touches it.
The fitted values are then evaluated on the held-out pokes with the recorded force, as for \method.
Without force, the fit is also less constrained: the fitted friction changes more from one held-out poke to the next (\cref{tab:noforce}).

\begin{table}[H]
\centering
\small
\fitcol{\begin{tabular}{@{}l rr@{}}
\toprule
Term & \method & \method without force \\
\midrule
Friction coefficient & \textbf{3.1} & 7.9 \\
Friction force & \textbf{2.9} & 8.7 \\
Inertia & \textbf{2.0} & 2.3 \\
\bottomrule
\end{tabular}}
\caption{Ratio of the largest to the smallest fitted value of each term when a different poke is held out, median over 21 sliding objects.}
\label{tab:noforce}
\end{table}

\section{VLM guess baselines}
\label{app:vlm}
\paragraph{Models.}
The five VLMs for comparison are Claude Opus~5.5~\citep{anthropic2026opus55}, Claude Fable~5.2~\citep{anthropic2026fable}, Gemini~4 Carbon~\citep{google2026gemini4carbon}, GPT~5.6 Sol~\citep{openai2026gpt56sol}, and GPT~6 Astra~\citep{openai2026gpt6astra}.
The models are given web search capabilities and thus allowed to access online product and materials information if needed.

\paragraph{Photo guess.}
The model receives one video frame of the object, with the laptop screen painted black so that the force readout from the probe connected to the laptop is hidden, and the size of the object mesh. The fitted values $\theta$ are coefficients of the density and friction maps, which have no direct physical meaning, so we ask each VLM for the physical quantities that these maps encode and convert its answer.
The prompt opens with: ``You are a blind baseline. Guess the physical values of one real object from the internet, one video frame and the size of its 3D mesh.'' 
For a sliding object, the model gives the mass, the center of mass, the inertia, the sliding friction (one value, or a different value for each region of the base, for example rubber feet and a plastic bottom), the ratio of starting to sliding friction, the changeover speed and the drag.
For a drawer, it gives the moving mass, the starting and the sliding friction force, and the damping.
Each value comes with a range, the reasoning and the sources. 

\paragraph{Poke video guess.}
Furthermore, since interaction history might improve a vision-only baseline, we perform an additional ablation where the VLM also receives, for each shown poke, one image of 8 frames evenly spaced over the poke and the motion after it, each labelled with its time.

\paragraph{From a guess to simulator values.}
A guess for a sliding object becomes the 19 values of \cref{app:physics}: the density field is solved so that the mass, the center of mass and the inertia match the guess, and the friction map is fitted to the guessed friction of each region of the base. Each guess is then simulated with the same simulator, poke windows and recorded force as \method.

\begin{figure}[!htb]
  \centering
  \includegraphics[width=\columnwidth]{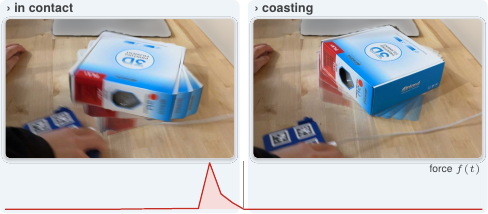}
  \caption{\textbf{Contact and coast.} A poke has two parts: the probe pushes the object (in contact), and after the release the object slides freely until it stops (coasting).}
  \label{fig:coast}
\end{figure}

\paragraph{Contact and coast.}
VLMs are not always disadvantaged in real2sim physics. Splitting each held-out probe poke at the release (\cref{fig:coast}) reveals a pattern on all 35 objects (\cref{tab:coast}).
While the probe pushes, the error of the one-photo guesses of Claude Opus~5.5 and Claude Fable~5.2 is about three times that of \method (36.9 to 40.9\,mm against 12.7\,mm).
During the free coast after the probe releases contact, the guesses and \method have nearly the same error (8.0 to 8.1\,mm against 7.8\,mm).
Upon examination, this makes sense because during a free slide, inertial terms like mass cancel out, and friction effects dominate in deciding the motion of the object.
After the release, an object of mass $m$ and speed $v$ slows down under its sliding friction $\mu$ and drag $b$ as
\begin{equation}
m\dot v=-\mu m g-b v
\quad\Longrightarrow\quad
\dot v=-\mu g-\frac{b}{m}\,v .
\label{eq:coast}
\end{equation}
The mass during coast only shows up in the speed term, but since speed fades as the object slows down, the sliding friction takes over the acceleration of the coasting region, and thus a free coast depends mostly on the sliding friction. Vision-language priors give an estimate of it from the surface material~\citep{chopra2025physgs,paul2026physvggt}, while the values that vision alone does not show, such as the net effect of the object's mass, its distribution, the starting friction and the joint laws, act only while a force is applied.
\begin{table}[H]
\centering
\small
\setlength{\tabcolsep}{4pt}
\fitcol{\begin{tabular}{@{}l rrr rrr@{}}
\toprule
 & \multicolumn{3}{c}{In contact} & \multicolumn{3}{c}{Coasting} \\
\cmidrule(lr){2-4}\cmidrule(l){5-7}
Source of $\theta$ & Slid. & Artic. & All & Slid. & Artic. & All \\
\midrule
Claude Opus 5.5 & 33.0 & 40.6 & 36.9 & \textbf{8.1} & 6.6 & 8.0 \\
Claude Fable 5.2 & 32.7 & 42.0 & 40.9 & 8.8 & 6.8 & 8.1 \\
\rowcolor{pbtint}\method & \textbf{19.6} & \textbf{8.4} & \textbf{12.7} & 8.9 & \textbf{5.6} & \textbf{7.8} \\
\bottomrule
\end{tabular}}
\caption{Median held-out error (mm) of the probe pokes of 35 objects, split at the release: while the probe pushes, and during the free coast that follows. Note the coast starts from the tracked state at the release.}
\label{tab:coast}
\end{table}

\section{Robot experiments}
\label{app:robots}
We perform rollouts on tasks where \method physics are used in planning, and compare our baselines' abilities to predict the recorded robot motion when the same rollouts are replayed in simulation. When it comes to designing the robot experiments, the \method baseline comparisons, especially our contact vs. coast result (\cref{tab:coast}), give us a way to reason about which robot tasks actually need a fitted $\theta$.
If a robot only strikes an object and lets it coast, common in the home setting of passing over items beyond a robot's reach, or closing articulated objects, we would expect a good VLM guess to do about as well as a \method fit in predicting or planning motion.
If the robot has to keep in contact and apply the right amount of force, such as moving a heavy box with occluded content, we would expect the fitted values to matter.
Lastly, in either case, we expect \method assets to have enough fidelity to enable zero-shot transfer between sim-based planning and a real world execution.

In total, our robot experiments cover 129 real rollouts on three robots: 28 UR5 strikes on objects, 4 UR5 strikes on a microwave door, 60 runs of the two YAM force sweeps, one YAM retargeting run, and 36 DexMate runs on three tasks, half with the force limit from a VLM guess and half with the force limit from the \method fit.
\begin{figure*}[!t]
\centering
\includegraphics[width=\textwidth]{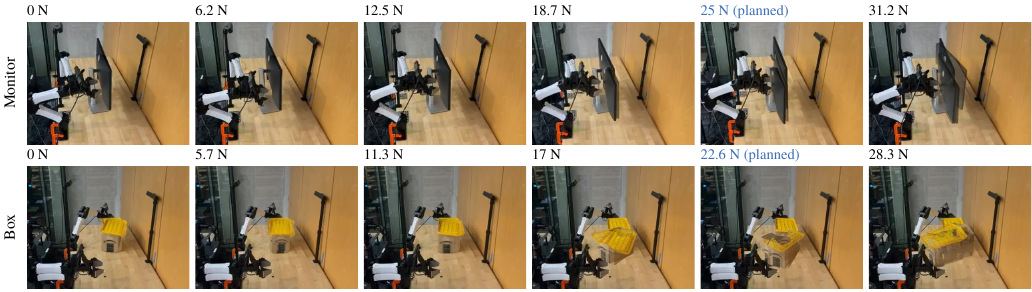}
\caption{\textbf{End positions in all 60 rollouts of the two force sweeps.} Each picture shows the start of one run, with the screen or the box overlaid at its end position in the 5 runs at that push force. The policy and the controller gains are the same in every run, and only the added push force changes.}
\label{fig:push_grid}
\end{figure*}

\paragraph{Pushing with a learned policy.}
A learned policy like MolmoAct2~\citep{fang2026molmoact2} outputs joint position targets $\vect{q}^\star$, and the robot joints track them with a joint PD controller with fixed gains,
\begin{equation}
\vect{\tau}=K_p(\vect{q}^\star-\vect{q})-K_d\,\dot{\vect{q}} .
\label{eq:pd}
\end{equation}
When there is contact, the arm presses only as hard as its tracking error times $K_p$. With the default gains, this force stays below what a heavy but common object needs, and the object fails to ever move. The usual remedies are to schedule the gains or to add a feedforward force, and both need to know how much force the object requires in order for the additional force to be applied safely.

\begin{figure}[!b]
\centering
\includegraphics[width=\columnwidth]{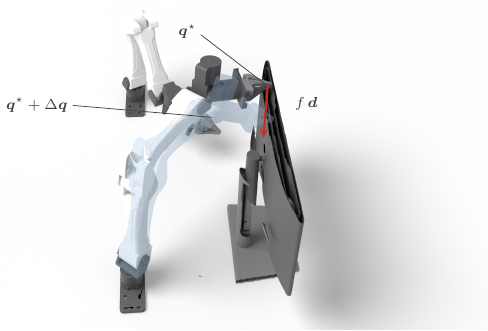}
\caption{\textbf{Feedforward push.} The joint targets $\vect{q}^\star$ of the policy move ahead by $\Delta\vect{q}$, so the tool presses along $\vect{d}$ with the force $f$ from the \method asset.}
\label{fig:alg_push}
\end{figure}

We test whether a \method asset can supply this force zero-shot.
Two YAM arms run MolmoAct2 \cite{fang2026molmoact2}, fine-tuned on teleoperated demonstrations, and one arm adds a feedforward push force $f$ along the push direction $\vect{d}$ (\cref{alg:push,fig:alg_push}).
The force $f$ is planned with a CEM search in simulation on the \method asset, before any robot run. We add it as a feedforward force by moving the joint targets slightly further along the push,
\begin{equation}
\Delta\vect{q}=K_p^{-1}J^{\top}f\,\vect{d},
\label{eq:lead}
\end{equation}
where $J$ is the Jacobian of the arm at the gripper. This makes the controller of \cref{eq:pd} press with the extra force $f$. This allows us to augment force feedforward on a kinematics-based policy like MolmoAct2.
With the planned force from \method, the zero-shot policy pushes the screen down in 5 of 5 runs and gets the lid of the box off in 3 of 5 runs (\cref{fig:push_grid}). Without it, the same policy fails in all 10 runs. This is also what the VLM baselines give: all five models of \cref{app:vlm} suggest a feedforward force of \SI{0}{N} for both tasks.
To compare the planned force with other force levels, we sweep $f$ from 0 to 125\,\% of it in steps of 25\,\%, with the same policy and controller gains and 5 runs per level. No other level gives a higher success on either task.

\begin{figure}[!t]
\centering
\includegraphics[width=\columnwidth]{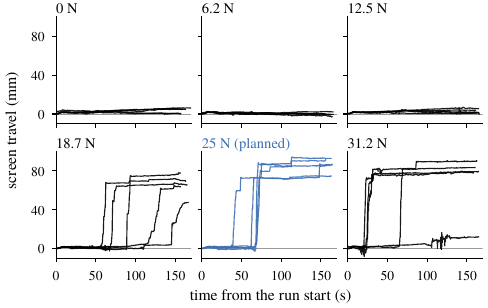}
\caption{\textbf{Monitor push over time.} Screen travel in the 30 runs of the force sweep, 5 runs per push force. Below \SI{18.7}{N} the screen moves at most \SI{6.2}{mm}. At the level of the planned force, every run pushes the screen down.}
\label{fig:monitor_travel}
\end{figure}

\emph{Monitor.} Our bi-manual YAM policy is fine-tuned on MolmoAct2~\citep{fang2026molmoact2} over teleoperation data to have one gripper hold the stand while the other pushes the screen down. The \method asset in simulation gives \SI{25}{N} as the smallest steady push that moves the screen through its travel within \SI{1}{s}. A run succeeds when the screen is pushed fully down.
At this planned force the screen goes down in 5 of 5 runs, by a median of \SI{86}{mm}, the largest of all levels (\cref{fig:monitor_travel}).
The policy alone, without our added feedforward force, never moves the screen (0 of 5 runs), and neither does a force of 6.2 or \SI{12.5}{N} (0 of 10 runs, at most \SI{6.2}{mm}). At \SI{18.7}{N} the screen goes fully down in 1 of 5 runs, against 5 of 5 at \SI{25}{N}. Claude Opus~5.5, for example, guesses a moving mass of \SI{3.4}{kg} and a starting friction of \SI{15}{N}, so its screen sinks under its own weight in simulation and thus no additional feedforward force is required. We also notice that blindly adding more force is not always optimal. At 125\,\% of the force planned with \method, the policy fails to push the screen down in run 2 of 5, after too much force caused the gripper to slip past the top of the monitor casing. After the experiments, we also noticed a visible scratch on the monitor casing, which resulted from too much force at the 125\,\% level.

\emph{Box.} In our second contact-based task, we fine-tune MolmoAct2~\citep{fang2026molmoact2} once again over teleoperation data from the bi-manual YAM, on the task of pushing a box from left to right with the left arm and subsequently lifting its lid with the right arm. The right arm can reach the lid only if the box slides far enough, so a run succeeds when the lid comes off, i.e., when the left arm has pushed the box far enough. Once again, the VLMs we tested suggest a feedforward force of \SI{0}{N}. Unseen to the VLMs, however, we place a heavy vise inside the box, and then perform pokes on it with \method. Planning in simulation on the \method box asset subsequently gives \SI{22.6}{N}, the force at which the box asset starts to slide, as the feedforward force for the left arm.
At the planned force the box slides in 5 of 5 runs, by a median of \SI{226}{mm}, and the task succeeds in 3 of 5 runs.
The policy alone, with \SI{0}{N} of feedforward force, never slides the box (0 of 5 runs), and neither does a force of 5.7 or \SI{11.3}{N} (0 of 10 runs, at most \SI{40}{mm}). At 75\,\% and at 125\,\% of the planned force the task succeeds in 1 of 5 runs each. Interestingly, we see again that past the planned force, the success rate drops, because the excessive force causes the box to slide into configurations that are unsafe or out of distribution for the right arm, which then cannot open the lid before the episode ends.

\begin{algorithm}[!htb]
\caption{Feedforward push for a learned policy}
\label{alg:push}
\small
\begin{algorithmic}[1]
\Require policy $\pi$, push force $f$ from a CEM search on the \method asset, push direction $\vect{d}$, joint stiffness $K_p$ of the arm controller
\Loop{} at \SI{30}{Hz}
\State $\vect{q}^\star \gets \pi(\text{images},\ \text{joint state})$ \Comment{joint targets}
\State $s \gets 1$ if the policy pushes along $\vect{d}$, else $0$ \Comment{ramped}
\State $\Delta\vect{q} \gets s\,K_p^{-1}J(\vect{q}^\star)^{\top}f\,\vect{d}$ \Comment{joint lead for the force $f$}
\State send $\vect{q}^\star+\Delta\vect{q}$ to the joint position controller
\EndLoop
\end{algorithmic}
\end{algorithm}

\paragraph{Force limits on a home robot.}
The DexMate Vega~\citep{dexmate_vega} is a wheeled humanoid robot with two arms, each with a six-axis force/torque sensor at the wrist. Its three tasks are pushing a door, turning a box and pushing a box (\cref{fig:robots}).
\emph{Planner.} For the two box tasks, an MPPI planner~\citep{williams2017mppi} in MuJoCo plans the arm motion on the Vega model by retargeting a recorded human push of the same box. For the door, the hand pushes the free edge of the door along its opening arc about the fitted hinge.
\emph{Force limit.} We replay each plan in simulation, once with the \method asset and once with an asset built from a VLM guess, and set each force limit just above the hand force that this simulation needs.
\emph{Safety filter.} On the real robot, the arm follows the plan while the filter reads the force at the wrist sensor, zeroed while the arm stands still before the push. When the force passes the limit, the filter stops the arm, and the arm holds its measured pose.
Each task has the same number of runs for each limit: 5 door pushes, 8 box turns and 5 box pushes, 36 runs in total. 
We measure task progress as the hand travel along the push up to the stop, divided by the mean hand travel of the finished runs of that task (\cref{fig:dexmate_progress}). With the \method limit, the robot finishes all 5 door pushes, 6 of 8 box turns and 4 of 5 box pushes. With the VLM limit, it finishes no door push, 2 of 8 box turns and no box push. The three \method runs that stop early, two box turns at 59\% and one box push at 23\%, show that the \method limit lies close to the force that the task needs.

\paragraph{Retargeting a human demonstration.}
The retargeting experiment is one recorded run of 16 pushes. The MacBook base turns 93.7$^\circ$, against 93.3$^\circ$ in the demonstration, and the real motion differs from the simulated motion by a median of \SI{20.4}{mm} and 3.7$^\circ$.

\begin{figure}[t]
  \centering
  \includegraphics[width=\linewidth]{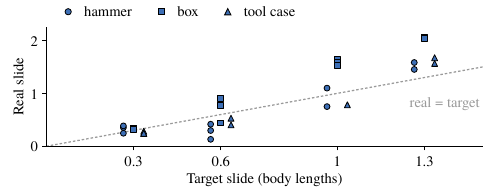}
  \caption{\textbf{Strike results.} Real slide against target slide for 28 UR5 strikes planned on \method assets in simulation.}
  \label{fig:strike}
\end{figure}

\begin{figure}[!htb]
\centering
\includegraphics[width=\columnwidth]{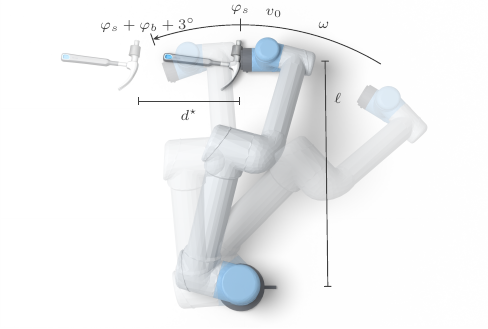}
\caption{\textbf{UR5 strike.} The base joint swings past the strike angle $\varphi_s$, so the tool tip, at a distance $\ell$ from the base axis, meets the object at the planned speed $v_0=\omega\ell$.}
\label{fig:alg_strike}
\end{figure}

\paragraph{Striking objects to a target distance.}
A home robot often must pass an object to a place beyond its reach, such as sliding a tool across a table to a person. These strikes are also the setting of the finding in \cref{sec:finding}. We use a UR5 for performing the strike. Its stiff joint position control (pose repeatability of \SI{0.1}{mm}~\citep{ur5spec}) carries a fast swing through the contact, which the compliant YAM arms cannot do.
The UR5 strikes a hammer, a box and a tool case so that each slides 0.3, 0.6, 1.0 or 1.3 body lengths. The strike speed is planned with a CEM search in simulation on the \method asset, and the arm delivers it with one swing of its base joint (\cref{alg:strike,fig:alg_strike}). Over 28 strikes, the real slide follows the target (Pearson $r=0.91$, \cref{fig:strike}), and the objects stop 0.25 body lengths from the target on average.

\begin{algorithm}[!htb]
\caption{UR5 strike to a target slide distance}
\label{alg:strike}
\small
\begin{algorithmic}[1]
\Require \method asset $\theta$, body length $L$, target $k$ in body lengths, strike angle $\varphi_s$ of the base joint, base acceleration $a$
\State $d^\star \gets kL$ \Comment{target slide}
\State $v_0 \gets$ CEM search on the asset for a slide of $d^\star$
\State $\ell \gets$ distance of the tool tip from the base axis
\State $\omega \gets v_0/\ell$ \Comment{base joint speed}
\State $\varphi_b \gets \omega^2/(2a)$ \Comment{braking angle}
\State swing the base joint to $\varphi_s+\varphi_b+3^\circ$ at speed $\omega$
\State the tool passes $\varphi_s$ at full speed, and the object slides freely
\end{algorithmic}
\end{algorithm}

\paragraph{Closing a microwave door.}
Another common application for a strike is on articulated objects. We use the UR5 arm to strike a microwave door closed. A sampling planner~\citep{howell2022predictive} chooses the strike speed in simulation on the \method asset. The door closes in 4 of 4 strikes, and the \method asset predicts the time to close within 0.05\,s on average, or within 13\% of the real swing time.

\section{Ablation of the friction and joint laws}
\label{app:ablation}

\paragraph{Friction law of sliding objects.}
We first restate the friction law of \cref{eq:coulomb} in the full form that our fits use. At support point $\vect{y}_k$, with normal load $N_k$ and sliding velocity $\vect{v}_k$, the friction force while the point slides is
\begin{equation}
\vect{f}_k=-\mu_k(s)\,N_k\,\frac{\vect{v}_k}{\|\vect{v}_k\|}-b\,\frac{N_k}{\sum_j N_j}\,\vect{v}_k .
\label{eq:law_full}
\end{equation}
While the point sticks, the spring to its anchor holds it with a force of at most $\mu_k(s)\,N_k$. The friction coefficient depends on the slip speed $s$ of the object~\citep{olsson1998app},
\begin{equation}
\mu_k(s)=\mu(\vect{y}_k)\left(1+(r-1)\,e^{-(s/v_s)^2}\right),
\label{eq:starting}
\end{equation}
where $\mu(\vect{y}_k)$ is the sliding friction from the friction map, $r\ge 1$ is the ratio of starting friction to sliding friction, and $v_s$ is the speed at which the friction changes from its starting value to its sliding value. The drag $b$ is shared between the support points in proportion to their normal load.

\Cref{tab:abl_sliding} changes one part of this law at a time and fits all 21 sliding objects again. The row without starting friction sets $r=1$, the row without drag sets $b=0$, and plain Coulomb friction sets both. The mass distribution $\rho(\vect{x})$, the friction map $\mu(\vect{y})$, the pokes and the search stay the same. Each poke is held out once, and we repeat each fit with three optimizer seeds.

Without the drag, the median held-out error rises from 23.3--25.6\,mm to 28.1--29.7\,mm. Plain Coulomb friction, with no drag and no starting friction, gives 25.8--29.9\,mm, and the full law has the lower error on 16 to 18 of the 21 objects. A friction term that grows with speed thus lowers the held-out error. The simplest model, plain Coulomb friction with a uniform density and one friction coefficient, has only two fitted values and gives 30.0\,mm with every seed, with a higher error than the full model on 18 to 20 of the 21 objects. Without starting friction ($r=1$), the error stays within the spread of the seeds, likely because a hand poke builds up its force quickly and rarely tests the moment an object starts to move; we keep $r\ge1$ because friction at rest is never below sliding friction. Yet objects that rest on rubber in our experiment, such as the soles of the shoes and the feet of the keyboards, can stick under a rising force before they start to move, which a starting friction above the sliding friction ($r>1$) can reproduce. We therefore keep the term, so that one law stays general across all objects.

\begin{table}[!htb]
\centering
\small
\setlength{\tabcolsep}{4pt}
\fitcol{\begin{tabular}{@{}l rrr@{}}
\toprule
 & \multicolumn{3}{c}{held-out error (mm) $\downarrow$} \\
\cmidrule(l){2-4}
Friction law & seed 1 & seed 2 & seed 3 \\
\midrule
\rowcolor{pbtint}\method (\cref{eq:law_full,eq:starting}) & 23.3 & 25.0 & 25.6 \\
No starting friction ($r=1$) & 23.4 & 22.7 & 24.9 \\
No drag ($b=0$) & 28.1 & 29.1 & 29.7 \\
Plain Coulomb ($r=1$, $b=0$) & 25.8 & 29.5 & 29.9 \\
\midrule
Plain Coulomb, no maps (2 values)$^\dagger$ & 30.0 & 30.0 & 30.0 \\
\bottomrule
\end{tabular}}
\caption{Median held-out error over the 21 sliding objects for each friction law, for three optimizer seeds. All rows fit the same pokes with the same search. $^\dagger$Uniform density and one friction coefficient.}
\label{tab:abl_sliding}
\end{table}

\paragraph{Joint law of articulated parts.}
\Cref{tab:abl_joint} removes one term of \cref{eq:joint} at a time and fits the 14 articulated parts again. Without the joint friction $\tau_f$, the median held-out error rises from 10.2--11.7\,mm to 20.7--22.1\,mm, with a higher error on 11 of the 14 parts. Without the damping $c$, it rises to 13.5--13.8\,mm. For the nine drawers, our fits let the damping $c$ change linearly over the travel, and one damping value gives 9.4--10.9\,mm against 8.5--8.9\,mm.

\begin{table}[H]
\centering
\small
\setlength{\tabcolsep}{4pt}
\fitcol{\begin{tabular}{@{}l rrr@{}}
\toprule
 & \multicolumn{3}{c}{held-out error (mm) $\downarrow$} \\
\cmidrule(l){2-4}
Joint law & seed 1 & seed 2 & seed 3 \\
\midrule
\multicolumn{4}{@{}l}{\emph{All 14 parts}} \\
\rowcolor{pbtint}\method (\cref{eq:joint}) & 10.2 & 10.8 & 11.7 \\
No joint friction ($\tau_f=0$) & 20.7 & 22.1 & 21.0 \\
No damping ($c=0$) & 13.5 & 13.7 & 13.8 \\
\midrule
\multicolumn{4}{@{}l}{\emph{9 drawers}} \\
\rowcolor{pbtint}\method & 8.9 & 8.5 & 8.5 \\
One damping value over the travel & 10.9 & 9.4 & 9.8 \\
\bottomrule
\end{tabular}}
\caption{Median held-out error over the articulated parts for each joint law, for three optimizer seeds.}
\label{tab:abl_joint}
\end{table}

\section{Cost of the capture hardware}
\label{app:cost}
\Cref{tab:cost} lists the capture hardware of \method next to that of ForceTwin~\citep{engelbracht2026forcetwin}, the closest method that fits physics from human interaction with a measured force. ForceTwin records with the handheld Hoi! gripper~\citep{engelbracht2026hoi}, so we take its parts from that paper. Prices are public list prices in November 2026. We leave out printed parts, cables and the computer that logs the data, and the two tactile sensors of the Hoi! gripper, which ForceTwin does not use.

\begin{table}[H]
\centering
\footnotesize
\setlength{\tabcolsep}{4pt}
\fitcol{\begin{tabular}{@{}l l r@{}}
\toprule
Function & Part & US\$ \\
\midrule
\multicolumn{3}{@{}l}{\emph{\method}} \\
Force & One-axis probe (\cref{app:hardware}) & 20 \\
Video and depth & iPhone 16 Pro or M4 iPad Pro~\citep{apple_iphone16pro} & 999 \\
\midrule
\multicolumn{3}{@{}l}{\emph{ForceTwin, with the Hoi! gripper}} \\
Force and torque & Bota SensONE, six-axis~\citep{bota_sensone} & 5,800--6,700$^\ast$ \\
Tool pose & Project Aria glasses~\citep{meta_ark} & not sold \\
Video and depth & ZED Mini stereo camera~\citep{stereolabs_zedmini} & 399 \\
Gripper motor & Dynamixel XM430-W350-T~\citep{robotis_xm430} & 310 \\
\bottomrule
\end{tabular}}
\caption{Capture hardware of \method and ForceTwin~\citep{engelbracht2026forcetwin} at public list prices in November 2026. The phone or tablet price is its starting price at launch. $^\ast$Converted from CHF 4,883--5,618.}
\label{tab:cost}
\end{table}

The hardware that \method adds to a consumer phone or tablet costs approximately \probecost. The listed parts of the Hoi! gripper cost about US\$6,500 to 7,400, and its tool pose comes from Project Aria glasses~\citep{engel2023projectaria}, a research device that is not sold and is available only to selected research partners through an application~\citep{meta_ark}.

\end{document}